\documentclass[10pt,twocolumn,letterpaper]{article}

\usepackage[pagenumbers]{cvpr} %

\usepackage{amsthm}
\usepackage{multirow}
\usepackage{cuted}
\usepackage{caption}

\usepackage{soul}
\soulregister\cite7
\soulregister\cref7

\usepackage{textcomp}

\usepackage{colortbl}
\definecolor{first}{RGB}{198,239,206}
\definecolor{second}{RGB}{255,235,156}
\definecolor{third}{RGB}{255,199,206}
\newcommand{\fst}[1]{\cellcolor{first}#1}
\newcommand{\snd}[1]{\cellcolor{second}#1}
\newcommand{\trd}[1]{\cellcolor{third}#1}

\makeatletter
\renewcommand\paragraph{\@startsection{paragraph}{4}{\z@}%
  {\dimexpr3.25ex-10pt\relax}%
  {-1em}%
  {\normalfont\normalsize\bfseries}}
\makeatother

\usepackage{newtxtext}
\usepackage{graphicx}
\usepackage{tikz}

\AtEndEnvironment{table}{\par\vspace{-5pt}}
\AtEndEnvironment{table*}{\par\vspace{-5pt}}

\definecolor{cvprblue}{rgb}{0.21,0.49,0.74}
\usepackage[pagebackref,breaklinks,colorlinks,allcolors=cvprblue]{hyperref}

\title{Eikonal Splines: Efficient Inverse Rendering of Time-Varying Refractive Media}

\author{Omkar Vengurlekar$^{1}$ \quad Hiroyuki Kubo$^{2}$ \quad Suren Jayasuriya$^{1}$\\
$^{1}$Arizona State University \quad $^{2}$Chiba University}

\makeatletter\patchcmd{\@maketitle}{\vskip .375in}{\vskip\dimexpr .375in-12pt\relax}{}{}\makeatother

\begin{document}
\maketitle

\newcommand{\volumes}{figures/results/real_six_plume_loo/neural_spline}
\newcommand{\shell}{figures/results/real_sdf/shell}
\newcommand{\frames}{figures/results/display_projection/neural_spline}
\newcommand{\fit}[5]{\node[inner sep=0] at ({#1 + #3 / 2}, {#2 + #4 / 2}) {\includegraphics[width=#3in, height=#4in, keepaspectratio]{#5}};}
\newcommand{\panel}[2]{\node[anchor=base, font=\fontsize{8}{9}\selectfont] at (#1, 0.035) {#2};}
\begin{strip}
  \centering
\begin{tikzpicture}[x=1in, y=1in]
  \useasboundingbox (0, 0) rectangle (6.875, 2.0);

  \node[draw=black!55, line width=0.5pt, rounded corners=2pt, fill=black!4, inner xsep=6pt, inner ysep=2.5pt,
        font=\fontsize{9}{10}\selectfont\bfseries] (head) at (3.4375, 1.91) {Eikonal Splines};
  \draw[black!60, line width=0.6pt] (1.135, 1.79) -- (5.775, 1.79) (head.south) -- (3.4375, 1.79);
  \foreach \x in {1.135, 3.4375, 5.775} \draw[-stealth, black!60, line width=0.6pt] (\x, 1.79) -- (\x, 1.70);
  \foreach \x in {2.269, 4.606} \draw[black!25, line width=0.4pt] (\x, 0.02) -- (\x, 1.68);

  \fit{-0.015}{0.66}{2.2}{1.02}{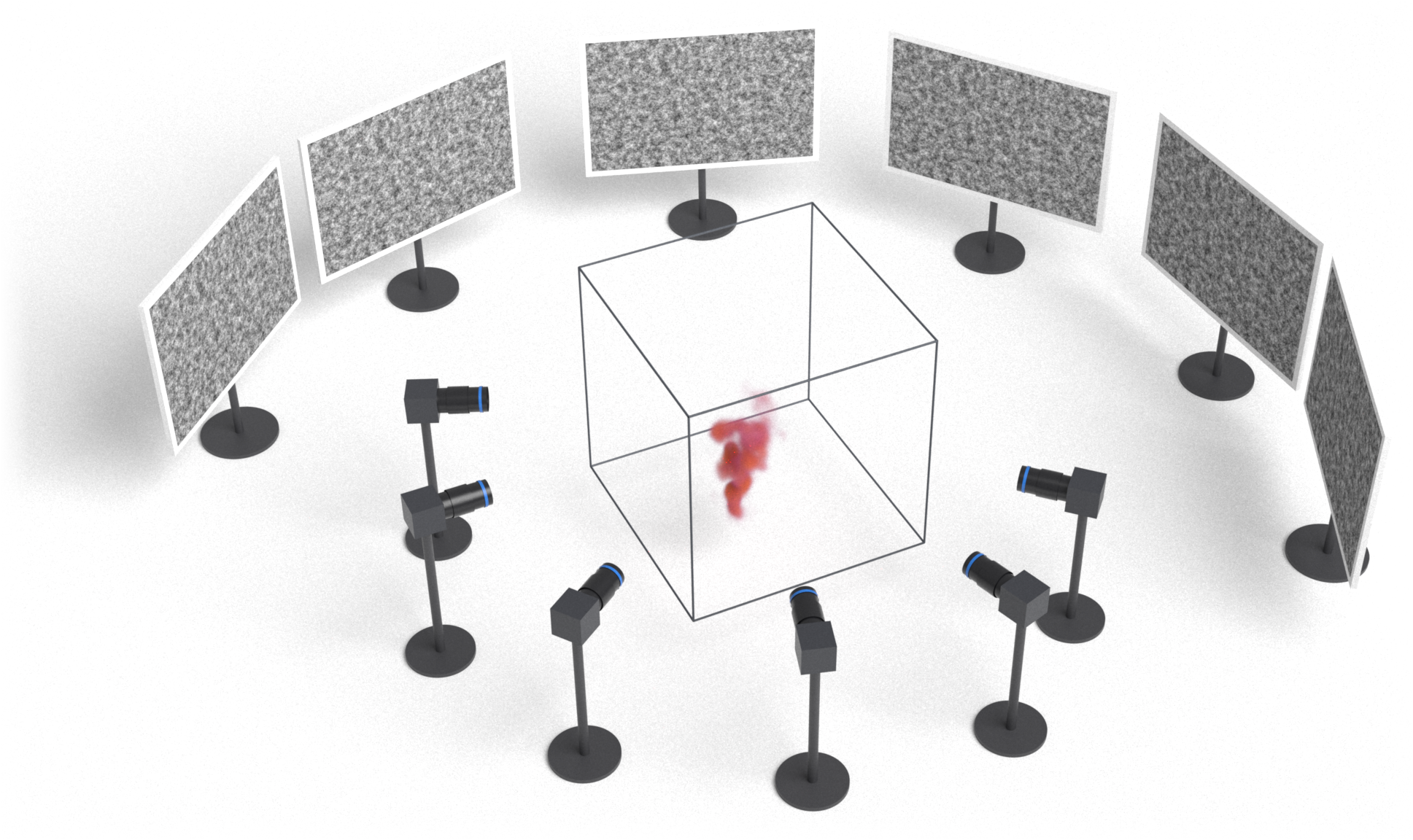}                %
  \fit{0.06}{0.16}{0.50}{0.46}{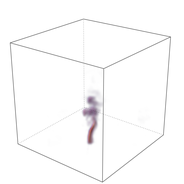}
  \fit{0.61}{0.16}{0.50}{0.46}{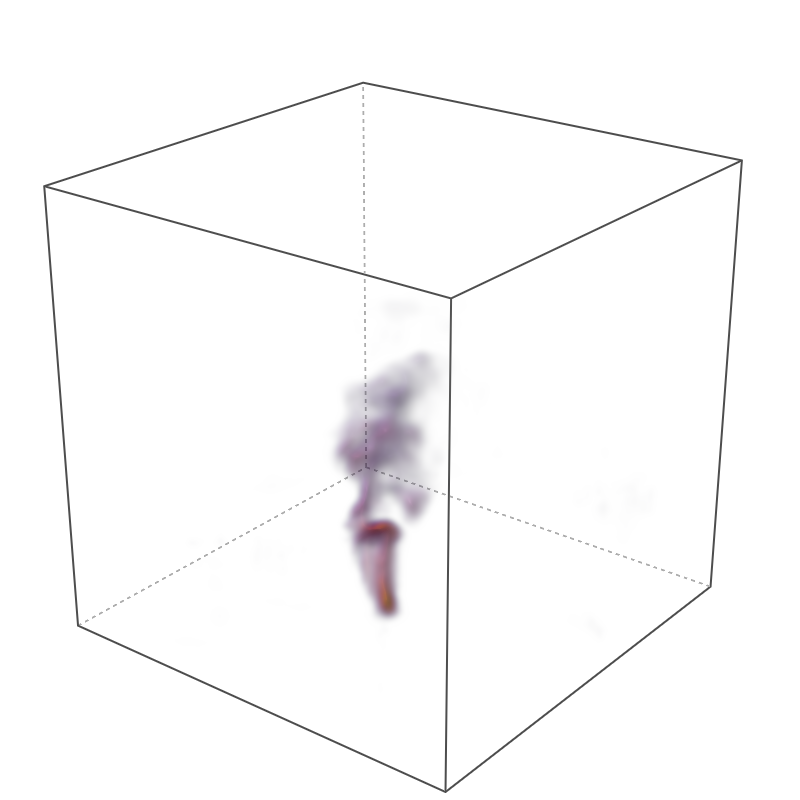}
  \fit{1.16}{0.16}{0.50}{0.46}{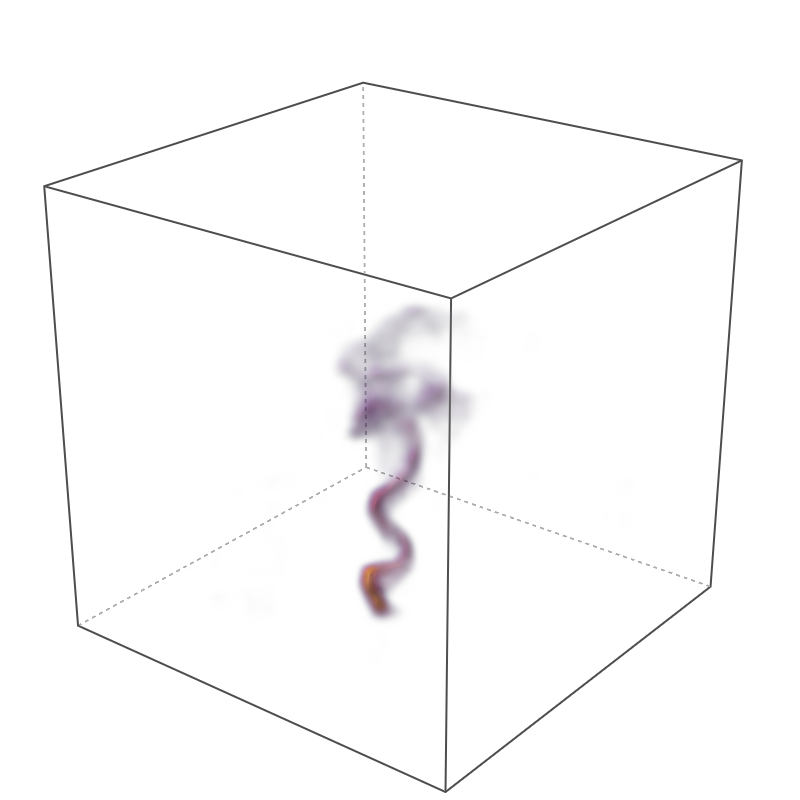}
  \fit{1.71}{0.16}{0.50}{0.46}{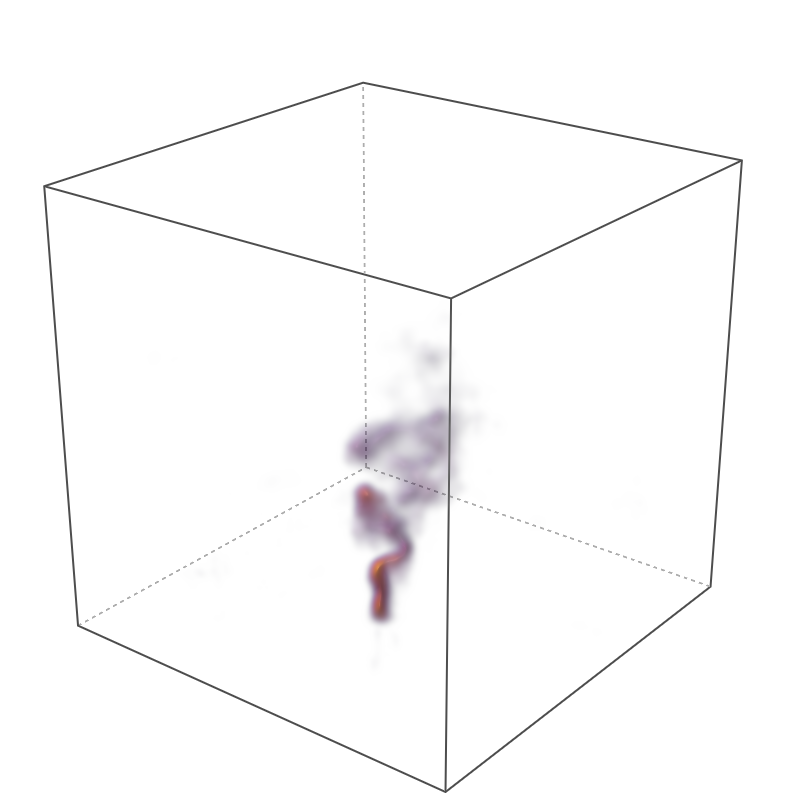}
  \panel{1.135}{(a) 4D BOS tomography}

  \fit{2.42}{0.66}{1.05}{1.02}{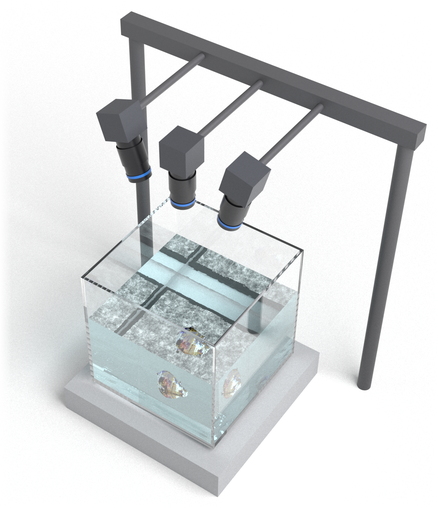}
  \draw[-stealth, line width=0.8pt, black!70] (3.52, 1.17) -- (3.66, 1.17);
  \fit{3.72}{1.185}{0.64}{0.495}{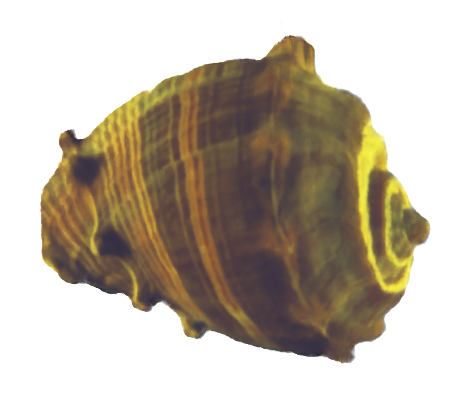}
  \fit{3.72}{0.66}{0.64}{0.495}{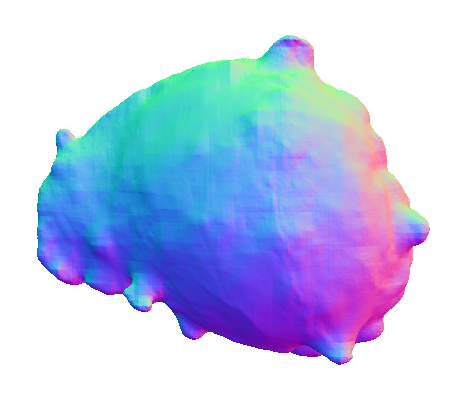}
  \fit{2.345}{0.16}{0.71}{0.46}{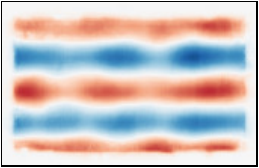}
  \fit{3.085}{0.16}{0.71}{0.46}{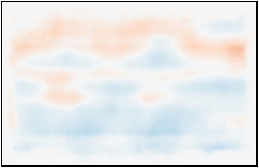}
  \fit{3.825}{0.16}{0.71}{0.46}{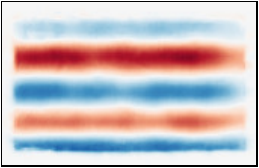}
  \panel{3.44}{(b) shape through water}

  \fit{4.675}{0.66}{2.2}{1.02}{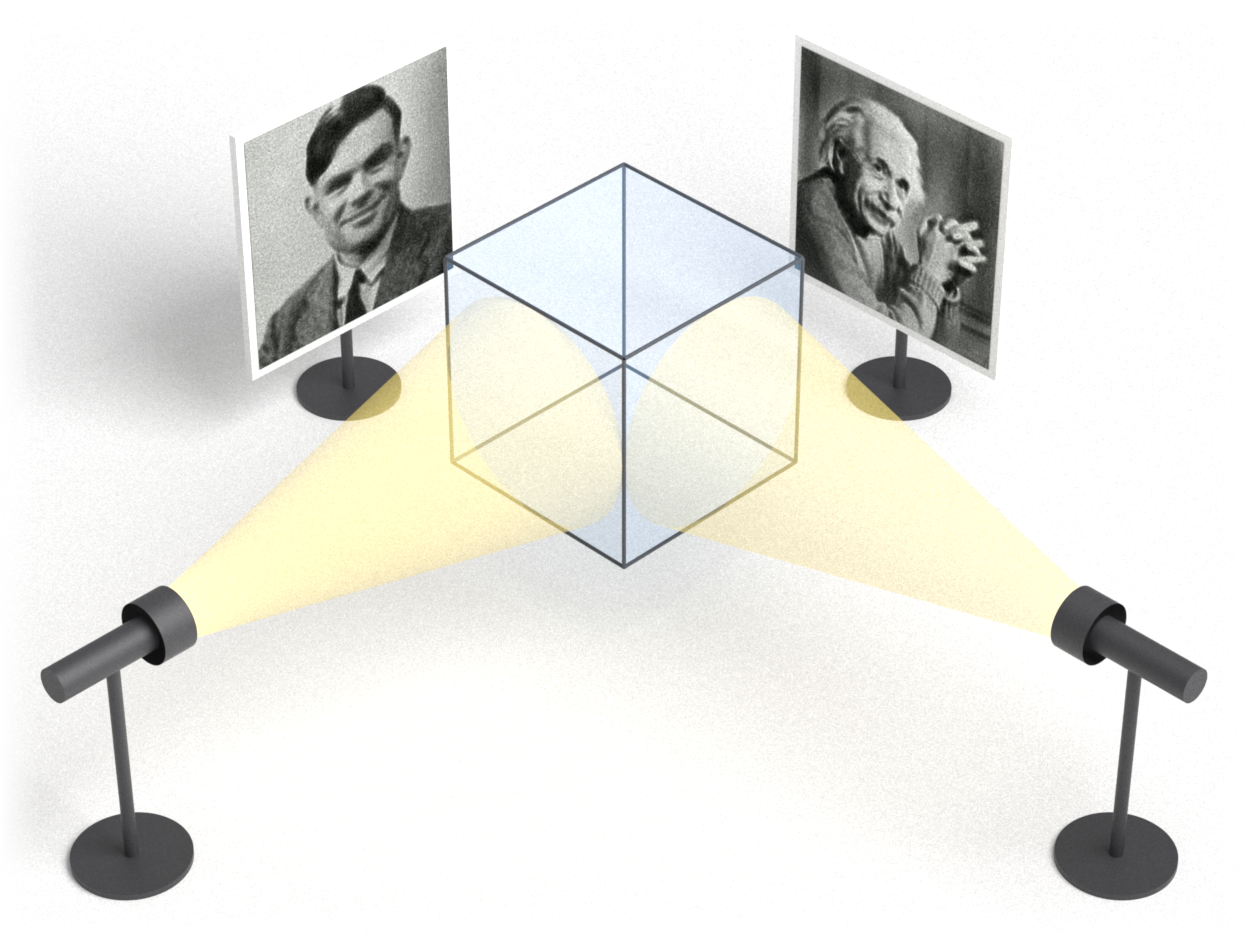}
  \fit{4.815}{0.16}{0.46}{0.46}{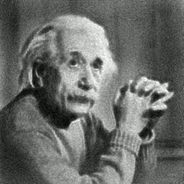}
  \fit{5.295}{0.16}{0.46}{0.46}{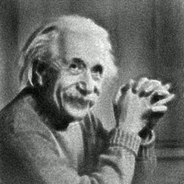}
  \fit{5.795}{0.16}{0.46}{0.46}{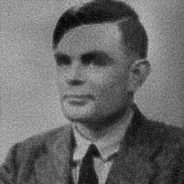}
  \fit{6.275}{0.16}{0.46}{0.46}{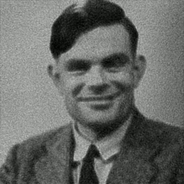}
  \panel{5.775}{(c) dynamic GRIN optimization}
\end{tikzpicture}
  \captionsetup{hypcap=false}
  \captionof{figure}{
    Our framework for inverse rendering for time-varying media shown on three applications: (a)~recovering heated air over time, (b)~recovering an object
    and the moving water above it, and (c)~designing a volume that projects two videos.
  }
  \captionsetup{hypcap=true}
  \label{fig:teaser}
\end{strip}

{\let\vfill\relax \begin{abstract}

Inverse rendering in time-varying refractive media requires repeatedly tracing and differentiating curved light paths through a field that is itself unknown. Neural fields provide useful priors for inverse rendering but are costly to evaluate and differentiate for a large number of rays, while directly optimized trilinear grids have gradients that jump between cells and overfit when views are few. We present Eikonal Splines, a differentiable inverse rendering framework combining neural priors with efficient, physically based curved-ray light transport. Our key insight is to leverage a spatiotemporal feature-plane neural network to generate a smooth cubic B-spline field, which allows efficient querying of the refractive index and its gradient in forward ray tracing while utilizing the spline's differentiability for efficient adjoint optimization in backward ray tracing. Our framework matches or improves the reconstruction accuracy and unseen-view generalization of both grid-based and neural baselines, and trains faster than the neural ones. We demonstrate its versatility on simulated and real data through background-oriented schlieren tomography in air and water, dynamic gradient-index optimization, and joint reconstruction of water surfaces and of objects under moving water.

\vfill

\end{abstract}}
\section{Introduction}
\label{sec:intro}

Differentiable rendering~\cite{nimier2019mitsuba} and neural
rendering~\cite{mildenhall2020nerf} have advanced image-based
3D reconstruction~\cite{wang2021neus} and estimation of shape
and reflectance~\cite{zhang2021nerfactor}. However, most neural reconstruction methods assume that light travels along straight rays through a homogeneous medium. In turbulent air and mixing liquids, variations in temperature, density, or composition create time-varying 3D refractive-index fields that bend light rays, causing image distortions and blur. While existing methods mitigate these image
degradations~\cite{thapa2021learning, Saha_2024_CVPR, zhang2024spatio}, recovering the
underlying 4D refractive-index field remains challenging,
as the unknown field itself determines the curved paths
of light~\cite{ihrke2007eikonal,pediredla2020path,teh2022adjoint}.
Efficient reconstruction and optimization of such fields
can enable applications in fluid-flow visualization,
gradient-index (GRIN) optics design, and acousto-optic light
steering and projection~\cite{atcheson2008time,
teh2022adjoint,pediredla2023megahertz}.

Recent methods for refractive field reconstruction have
largely followed two approaches. Many solutions~\cite{teh2025indoor,tandi2026single,zhou2026eventbost,he2024neural,he2026tensor,lu2026neural} approximate ray trajectories, often sampling the refractive field along straight reference paths and leveraging neural networks as priors. These approximations work well under weak refraction, as in typical transparent gas flows, but
become inaccurate when rays deviate substantially from
their assumed paths~\cite{higuchi2020recovering,
teh2022adjoint,zhou2026eventbost}. 
Unlike straight-ray approximations, Teh~\etal~\cite{teh2022adjoint} introduced adjoint nonlinear ray tracing, enabling differentiation through curved rays with memory requirements independent of the number of tracing steps. They demonstrated applications in GRIN lens design, optical displays, and static gas-flow reconstruction. Bemana~\etal~\cite{bemana2022eikonal} and Zhao~\etal~\cite{zhao2024single} trace curved rays through neural fields, for novel-view synthesis of refractive objects and for single-view refractive tomography, respectively.

A central challenge is choosing a representation for the refractive field and how to learn it. Directly
optimizing the refractive indices on a voxel grid by inverse rendering curved rays is physically accurate, but
under-constrained with few views~\cite{zhao2024single}: in our experiments, it fits the training cameras and fails
on unseen views. Such a grid is also typically interpolated trilinearly, which makes the refractive-index gradient
discontinuous at voxel boundaries. Since ray bending depends on this gradient, errors accumulate along the ray
path~\cite{li2005spline} and leave visible grid artifacts.

Neural fields provide an implicit prior to regularize the inverse problem, but evaluating them repeatedly along curved rays is computationally expensive. Finally, most existing methods are designed for a single application, rather than several inverse rendering problems.  

We present Eikonal Splines, a differentiable framework that combines neural field priors with efficient, physically accurate curved-ray transport for inverse rendering of time-varying refractive media. A neural network with learned feature planes~\cite{fridovichkeil2023kplanes,cao2023hexplane,he2026tensor} generates cubic B-spline coefficients on a regular spatiotemporal lattice, which we optimize by analysis-by-synthesis with adjoint nonlinear ray tracing~\cite{teh2022adjoint} for a variety of applications. In particular, we make the following contributions:
\begin{itemize}
    \item We introduce a neural representation that generates cubic B-spline coefficients on a spatiotemporal lattice, combining implicit regularization under sparse observations with continuous spatial gradients and Hessians for adjoint nonlinear ray tracing, without repeated network evaluations along rays.
    \item We derive gradients from adjoint ray sensitivities to the spline coefficients, enabling end-to-end optimization of the neural generator, and accelerate lattice generation through feature-plane reuse, separable coordinate projections, and fused GPU kernels.
    \item We demonstrate a unified framework across three inverse problems: time-varying BOS tomography for both air and water, shape and radiance reconstruction through moving water, and dynamic GRIN optics optimization.
\end{itemize}

We evaluate our framework on three hardware prototypes under weak refraction and in simulations with ray bending greater than a radian. Across these settings, our method matches or outperforms application-specific grid-based and neural baselines.  Code and data will be made available shortly.

\section{Related Work}
\label{sec:related}

\paragraph{Imaging through refractive media.} Spatial variations in refractive index deviate light rays from straight paths, caused by either refraction at sharp interfaces via Snell's law~\cite{hecht2017optics} or curved rays due to propagation in a continuously varying medium described by the eikonal equation~\cite{ihrke2007eikonal,ament2014refractive,pediredla2020path}. Much computer vision research has focused on improving image quality through refractive media such as water~\cite{efros2004seeing,tian2009seeing,li2018water, james2019restoration, li2021unsupervised,thapa2021learning} and turbulent air~\cite{zhu2013removing,Saha_2024_CVPR, zhang2024spatio} with downstream applications in object detection/segmentation~\cite{oreifej2013simultaneous,lian2023watermask,qin2024unsupervised} and 3D reconstruction~\cite{treibitz2012flat,jordt2013refractive,xiong2021inthewild,zhan2023nerfrac}. Our work is focused on estimating the refractive field itself through camera measurements, although we do show applications in shape through water.

\paragraph{Estimating refractive media from images.} Foundational work in recovering refractive surfaces and media leveraged light path triangulation~\cite{murase1992surface, kutulakos2008theory,morris2011dynamic}. Recently, neural and differentiable rendering learn the refractive field in a self-supervised fashion. NeRF-inspired methods include single-view~\cite{zhao2024single} and multi-view inverse rendering~\cite{he2024neural,li2024neural,lu2026neural}. Further research has integrated physics-based eikonal rendering~\cite{hu2024reconstruction} and solving the refractive field jointly over space and time~\cite{molnar2025time}. Physics-informed neural networks also support refractive inverse rendering~\cite{raissi2019physics,cai2021flow,molnar2023estimating}, including single-view methods~\cite{teh2025indoor,tandi2026single}.

Closest to our work are the adjoint nonlinear ray tracing of Teh~\etal~\cite{teh2022adjoint} and the neural rendering method of He~\etal~\cite{he2026tensor}. Teh~\etal derive the adjoint of nonlinear ray tracing, which differentiates through curved rays with memory independent of the number of steps, and use it to recover a static refractive field stored on a voxel grid. They do not consider time-varying media, and we show that one such grid per frame does not generalize to unseen views, even with smoothness priors.
He~\etal~\cite{he2026tensor} represent the time-varying refractive field with HexPlane-style feature
planes~\cite{cao2023hexplane,fridovichkeil2023kplanes}, decoded by an MLP at every ray sample. They integrate the index gradient along straight rays and train a second network to correct for the bending that the straight path misses. We use similar planes but decode them once per iteration onto a spline lattice, and trace curved rays through it. This trains two to six times faster and stays accurate under strong refraction, where straight rays no longer hold.

\paragraph{Background-oriented schlieren imaging.} For applications involving imaging transparent gas flows, background-oriented schlieren (BOS) uses a textured background and a camera to observe distortions caused by the refractive medium and compute deflections~\cite{dalziel2000whole,raffel2000applicability,meier2002computerized,raffel2015background,settles2017review}. Early solutions for the 3D tomography utilized symmetry and stationary flow assumptions~\cite{venkatakrishnan2004density,goldhahn2007background}. Atcheson~\etal~\cite{atcheson2008time} were among the first to capture
non-stationary flows using 16 synchronized cameras to recover the time-varying 3D refractive field. Further extensions simplified the method into a single optimization~\cite{nicolas2016direct} and included deflection sensing in the inversion itself~\cite{grauer2020fast}. We show that our framework can naturally perform BOS tomography for both air and water, as well as other applications of interest. 

\paragraph{GRIN optics design.} Gradient-index (GRIN) optics~\cite{gomezreino2002gradient} are used extensively with recent advances to fabricate arbitrary GRIN designs~\cite{dyllaspears2020printed}. Inverse refractive design for surfaces has included microfacets~\cite{papas2011goal} and continuous surfaces~\cite{schwartzburg2014high}. Differentiable renderers have shown theoretical examples of learning a GRIN refractive volume to display different projected caustics~\cite{nimier2019mitsuba,teh2022adjoint}. In this paper, we show applications of time-varying GRIN optics, including an expanding Luneburg lens and a dynamic caustic display, the latter of which could be realized using acousto-optics~\cite{pediredla2023megahertz,sirikonda2025structured}.

\section{Method}
\label{sec:method}

\begin{figure*}[t]
  \centering
  \includegraphics[width=0.87\textwidth]{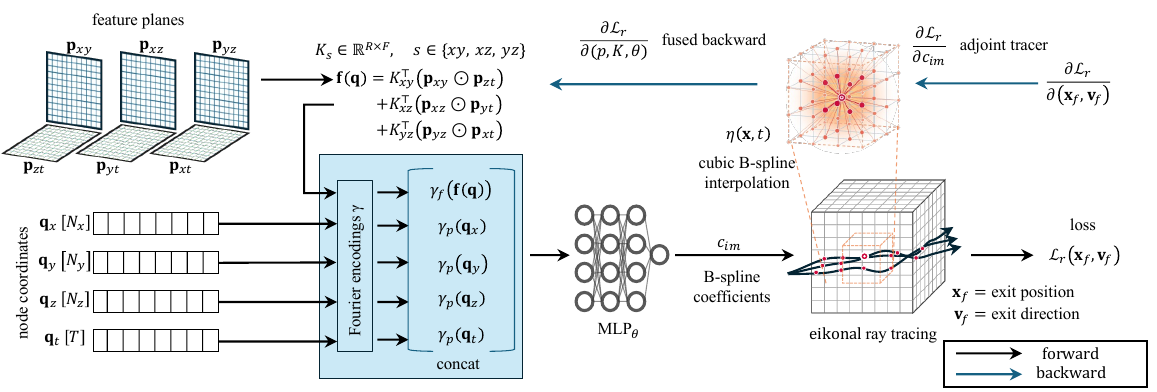}
  \caption{\textbf{Method overview.} Feature planes and an MLP generate the coefficients $c_{im}$ of a cubic B-spline; rays are traced through it by the eikonal equation, and the adjoint tracer and a fused backward pass return the loss gradient (blue) to the planes and the MLP.}
  \label{fig:pipeline}
\end{figure*}

\cref{fig:pipeline} shows our full pipeline. Six feature planes~\cite{fridovichkeil2023kplanes,cao2023hexplane,he2026tensor} and a custom fused MLP~\cite{mueller2021radiance,mueller2022instant} estimate the coefficients of a B-spline on a grid. The B-spline interpolates the refractive-index field with continuous spatial gradients and closed-form derivatives, which the forward and backward ray tracing~\cite{ihrke2007eikonal,teh2022adjoint} use for inverse rendering.

\subsection{Problem setting}
\label{sec:problem}

We seek to reconstruct the time-varying refractive index $\eta(\mathbf{x}, t)$ inside a volume $V \subset \mathbb{R}^3$, which changes as compared to the reference constant index $\eta_0$ (e.g., air, still water, etc.). Light crosses $V$ far faster than $\eta$ changes, so a ray at any given time $t_0$ sees the frozen field $\eta(\cdot, t_0)$ and bends continuously inside $V$ (see \cref{sec:eikonalrenderer} for the forward rendering details). A single ray in the space of rays, $r \in \mathcal{R}$, enters $V$ at a given position and direction state $(\mathbf{x}_0, \mathbf{v}_0)$ and leaves it in a state
$(\mathbf{x}_f, \mathbf{v}_f)$ that depends on $\eta$. The inverse rendering problem is to recover $\eta$ (which is never observed directly) from our observations of captured rays exiting the volume, by minimizing the following equation:
\begin{equation}
  \eta^* =\operatorname*{argmin}_{\eta} \; \sum_{r \in \mathcal{R}} \mathcal{L}_r\big(\mathbf{x}_f(r; \eta), \mathbf{v}_f(r; \eta)\big).
  \label{eq:objective}
\end{equation}
Each application defines its own loss $\mathcal{L}_r$ on the exit position, the exit direction, or both: the displacement of a background pattern seen by a camera for BOS tomography, a target image on a screen for GRIN lens optimization, and the color of a radiance field rendered along the exit ray for shape through water; the supplement gives each loss in full.

\subsection{Eikonal rendering}
\label{sec:eikonalrenderer}

For our forward model, we adopt a geometrical optics-based ray equation for curved ray tracing~\cite{ihrke2007eikonal}. For each time $t$, we treat the refractive-index field as static during each ray's transit and introduce the canonical parameter $\sigma$, defined by
$d\sigma = ds/\eta(\mathbf{x}(s),t)$~\cite{teh2022adjoint, Sharma:82}, where $s$ denotes arc length. With the optical momentum $\mathbf{v}=d\mathbf{x}/d\sigma$, the ray follows Hamilton's equations in canonical form~\cite{ihrke2007eikonal}:
\begin{equation}
    \frac{d\mathbf{x}}{d\sigma} = \mathbf{v}, \qquad
    \frac{d\mathbf{v}}{d\sigma}
    = \eta\bigl(\mathbf{x}(\sigma),t\bigr)
      \nabla_{\mathbf{x}}\eta\bigl(\mathbf{x}(\sigma),t\bigr).
    \label{eq:hamiltons_ray_equation}
\end{equation}
Here $\mathbf{v}$ is the index-scaled direction, %
so a ray enters the volume $V$
with $\mathbf{v}_0 = \eta_0\,\hat{\mathbf{d}}$ where $\hat{\mathbf{d}}$ is the unit ray direction.
We numerically integrate Hamilton's equations using
the symplectic Euler method~\cite{ihrke2007eikonal,teh2022adjoint} with step size
$\Delta\sigma$:
\begin{equation}
\begin{aligned}
  \mathbf{v}_{k+1}
  &= \mathbf{v}_k
     + \Delta\sigma\, \eta(\mathbf{x}_k,t)
       \nabla_{\mathbf{x}}\eta(\mathbf{x}_k,t), \\
  \mathbf{x}_{k+1}
  &= \mathbf{x}_k
     + \Delta\sigma\,\mathbf{v}_{k+1},
\end{aligned}
\label{eq:integrator}
\end{equation}
where $\mathbf{x}_k$ and $\mathbf{v}_k$ denote the
ray position and optical momentum at
$\sigma_k=\sigma_0+k\Delta\sigma$, respectively.

Straight-ray models~\cite{teh2025indoor,tandi2026single,he2026tensor,lu2026neural}, which integrate the index gradient along an unbent ray, are accurate under weak refraction but break down as rays bend, as our GRIN experiment with $|\Delta\eta|$ up to 0.4 shows (\cref{tab:luneburg}).

\subsection{Neural Splines for Refractive Field Estimation}
\label{sec:neuralsplines}

The integrator in \cref{eq:integrator} queries $\eta$ and $\nabla\eta$ at every step of every ray, and its adjoint (\cref{sec:adjoint}) also needs the Hessian. With a neural field, each of these queries evaluates and differentiates a network~\cite{zhao2024single}, which is expensive along curved rays, where every step depends on the previous one. A voxel grid~\cite{teh2022adjoint} makes each query a fast lookup, but its gradient is discontinuous, and every voxel is an independent unknown. Our representation keeps the local lookup and generates the grid with a network: the network is evaluated only at the nodes of a fixed space--time lattice, and its outputs are the control coefficients of a cubic B-spline. Rays query the spline, not the network. This separates network evaluation from ray tracing, gives a continuous, closed-form gradient and Hessian, and ties all coefficients, across space and time, to one set of network parameters.

\paragraph{Network design.} 
Following He~\etal~\cite{he2026tensor}, our lattice generator uses six learned
two-dimensional feature planes
$\mathbf{p}_{ab}\in\mathbb{R}^{N_a\times N_b\times R}$,
where $ab\in\{xy,xz,yz,xt,yt,zt\}$ and $R$ is the number
of channels per plane.
For a spatio-temporal coordinate $\mathbf{q}=(x,y,z,t)$, we sample each plane
at its corresponding coordinate pair to obtain an $R$-dimensional feature vector.
We combine complementary plane pairs using Hadamard products
and sum their learned linear projections:
\begin{equation}
\mathbf{f}(\mathbf{q})
= \sum_{s\in\{xy,\,xz,\,yz\}} K_s^\top
  \bigl(\mathbf{p}_{s}(\mathbf{q})\odot\mathbf{p}_{\bar{s}}(\mathbf{q})\bigr),
\label{eq:plane_features}
\end{equation}
where $\bar{s}$ is the space--time plane of the axis missing from $s$ ($\overline{xy}=zt$, $\overline{xz}=yt$, $\overline{yz}=xt$) and $\mathbf{p}_{s}(\mathbf{q})$ is plane $s$ sampled at the matching coordinates of $\mathbf{q}$. Here $\odot$ is the element-wise product and $K_s\in\mathbb{R}^{R\times F}$ are learned projections, so $\mathbf{f}(\mathbf{q})\in\mathbb{R}^{F}$. An MLP maps the concatenated Fourier encodings of the coordinates and of the features $\mathbf{f}(\mathbf{q})$ to a B-spline coefficient of the refractive-index field:
\begin{equation}
c_{im}
=
\mathrm{MLP}_{\theta}
\left(
\left[
\gamma_f(\mathbf{f}(\mathbf{q}_{im});\gamma_p(\mathbf{q}_{im}))
\right]
\right),
\label{eq:neural_controls}
\end{equation}
where $\mathbf{q}_{im}$ is the space--time coordinate of lattice node $i$ at frame time $t_m$. These coefficients define the spatiotemporal spline field described in \cref{eq:field}.
We optimize the planes, projections, and MLP jointly
through the spline renderer; the spline coefficients are
generated intermediate variables rather than
independently optimized parameters.

\subsection{Forward and inverse rendering using the spline field}
\label{sec:adjoint}

The network described in the previous subsection outputs one coefficient $c_{im}$ for every node $i$ of an
$N_x\times N_y\times N_z$ lattice at every frame time $t_m$, $m=1,\dots,T$. They define the field
\begin{equation}
\eta(\mathbf{x},t)
= \eta_0+\sum_{m=1}^{T}\phi_m(t)\sum_{i} c_{im}\,B_i(\mathbf{x}),
\label{eq:field}
\end{equation}
where $\eta_0$ is the ambient index and $\mathbf{x}$ is the point at which the field is queried. $B_i(\mathbf{x})$
is the interpolation weight of node $i$ at $\mathbf{x}$, given by the uniform cubic B-spline of the offset between
$\mathbf{x}$ and the node along each axis, and $\phi_m$ is the linear hat function that equals one at $t_m$ and zero
at every other frame time. 
We use cubic B-splines because they are the lowest-degree splines with continuous spatial Hessians, which appear in the adjoint equations. Quadratic B-splines have continuous gradients but discontinuous Hessians; in our ablations (supplement), they yield higher errors than cubic B-splines on held-out heated-air views and the Luneburg lens, and leave faint axis-aligned streaks on hot water. Trilinear interpolation performs worse still, with visible grid artifacts.

\paragraph{Discrete adjoint.}
To backpropagate through the eikonal renderer, we follow the adjoint-state approach of
Teh~\etal~\cite{teh2022adjoint}: each ray is retraced backward from its exit state while a pair of adjoint
variables carries the loss gradient along it, so no intermediate ray state has to be stored.
Let $\mathcal{L}_r$ be the loss of \cref{eq:objective} on the exit state $(\mathbf{x}_f,\mathbf{v}_f)=(\mathbf{x}_N,\mathbf{v}_N)$, reached after $N$ steps of \cref{eq:integrator}, with adjoints
$\boldsymbol{\lambda}_k=\partial \mathcal{L}_r/\partial\mathbf{x}_k$ and $\boldsymbol{\mu}_k=\partial \mathcal{L}_r/\partial\mathbf{v}_k$.
Transposing the Jacobian of \cref{eq:integrator} gives the backward updates~\cite{teh2022adjoint}
\begin{equation}
\begin{aligned}
\boldsymbol{\mu}_k
&= \boldsymbol{\mu}_{k+1}
   + \Delta\sigma\,\boldsymbol{\lambda}_{k+1}, \\
\boldsymbol{\lambda}_k
&= \boldsymbol{\lambda}_{k+1}
   + \Delta\sigma\,
     \mathbf{H}(\mathbf{x}_k,t)\boldsymbol{\mu}_k,
\end{aligned}
\label{eq:adjoint}
\end{equation}
initialized by the terminal loss gradients and evaluated for $k=N-1,\ldots,0$ along the retraced path, where
\begin{equation}
\mathbf{H}
=
\nabla_{\mathbf{x}}\eta
\big(\nabla_{\mathbf{x}}\eta\big)^\top
+
\eta\,\nabla_{\mathbf{x}}^2\eta
\label{eq:hessian}
\end{equation}
is the spatial Jacobian of $\eta\nabla_{\mathbf{x}}\eta$. The adjoint state is transported by $\mathbf{H}$, which is continuous for the cubic B-spline. Under trilinear
interpolation, as used by Teh~\etal~\cite{teh2022adjoint}, the gradient jumps across voxel faces and the diagonal
of the Hessian vanishes inside every voxel, so the adjoint is transported by a discontinuous operator.

\paragraph{Parameter gradients.}
From \cref{eq:field}, for a given node $i$ and frame $m$, let $\beta_{im}(\mathbf{x},t)=\partial\eta/\partial c_{im}=B_i(\mathbf{x})\,\phi_m(t)$. Differentiating the momentum updates gives (see supplement for the full derivation):
\begin{equation}
\frac{\partial \mathcal{L}_r}{\partial c_{im}}
= \sum_{k=0}^{N-1}\Delta\sigma\,
   \boldsymbol{\mu}_k^\top
   \left[
     \eta_k\nabla_{\mathbf{x}}\beta_{im,k}
     + \beta_{im,k}\nabla_{\mathbf{x}}\eta_k
   \right],
\label{eq:splat}
\end{equation}
where $\beta_{im,k}=\beta_{im}(\mathbf{x}_k,t)$ and $\eta_k=\eta(\mathbf{x}_k,t)$ are evaluated at step $k$ of the
ray. Each sample scatters into the $4^3$ coefficients around it in the slice of its frame, and the gradient then flows through the feature planes and MLP weights by backpropagation. The tracer is a PyTorch autograd function on the exit states, so any differentiable loss on them trains the field. In the supplement, we describe our choice of basis functions, derive \cref{eq:splat} and the resulting splat onto the coefficients, and compare the derivatives of trilinear and cubic interpolation.

\subsection{GPU-accelerated lattice generation}
\label{sec:acceleration}

While adjoint ray tracing avoids storing ray trajectories, each optimization step still requires generating a dense coefficient lattice and differentiating through its neural generator. Naively evaluating the generator at every lattice node repeats
plane interpolation and coordinate projections, and produces large intermediate activations. We address these costs through table reuse and fused GPU evaluation.

\paragraph{Table reuse.}
The regular lattice allows computations to be shared across
nodes with common coordinates. Following related work on
coordinate separability~\cite{zheng2022trading,liang2022coordx},
we decompose the first-layer coordinate projection into four
axis-dependent terms and cache them at only
$A=N_x+N_y+N_z+K$ locations, where $K$ is the number of frames used per training step, drawn at random from the $T$ frames. Likewise, we precompute the
six feature-plane samples at their unique coordinate pairs,
rather than interpolating at every lattice node. Each node
gathers the cached values to evaluate \cref{eq:plane_features}.
The resulting operation counts are summarized in
\cref{tab:reuse_cost}; feature encoding and its projection
remain per-node operations.

\begin{table}[t]
\caption{
Operation counts for coordinate projection and plane sampling per generated lattice.
Here, $L_p$ is the number of coordinate Fourier levels, $H$ the first-layer width, $M=N_xN_yN_zK$, $A=N_x+N_y+N_z+K$ and $S=N_xN_y+N_xN_z+N_yN_z+K(N_x+N_y+N_z)$. The lower rows give the counts for our default $97^3\times 8$ lattice with $L_p=3$ and $H=128$.
}
\centering
\small
\begin{tabular*}{\columnwidth}{@{\extracolsep{\fill}}lcc@{}}
\toprule
Operation & Naive & Ours \\
\midrule
Coordinate-projection MACs
& $8L_pHM$ & $2L_pHA$ \\
Bilinear plane samples
& $6M$ & $S$ \\
\midrule
Coordinate-projection MACs
& $2.2\times10^{10}$ & $2.3\times10^{5}$ \\
Bilinear plane samples
& $4.4\times10^{7}$ & $3.1\times10^{4}$ \\
\bottomrule
\end{tabular*}
\label{tab:reuse_cost}
\end{table}

\paragraph{Fused evaluation.}
Following fully fused MLP implementations~\cite{mueller2021radiance,mueller2022instant}, we fuse per-node computations into a GPU kernel operating on lattice tiles. It gathers precomputed tables and evaluates feature products, projections, Fourier feature encodings, and the MLP without writing intermediate tensors to global memory. We retain only per-node features and first-layer pre-activations for backpropagation. Backward kernels recompute the remaining activations and accumulate parameter gradients using register-resident accumulators and atomic updates. On a $97^3\times 8$ lattice, a forward and backward generator pass takes 70\, ms, against 664\, ms for the same network with standard framework operations (details in the supplement).

\section{Simulations and Hardware Setup}
\label{sec:setups}

\subsection{Simulator}

To generate simulated data, we implement curved-ray transport in Mitsuba~3~\cite{Jakob2020DrJit} as two plugins: a volume that represents the refractive index as a cubic B-spline, and an integrator that steps rays through it with the symplectic-Euler update of \cref{eq:integrator}. Rays bend only inside the volume and travel straight outside it.

\textbf{BOS simulations.} We build a digital twin of our schlieren hardware (\cref{sec:hardware}) and use a large-eddy simulation of a spray-combustion flame~\cite{HADADPOUR2022112082}, released with He~\etal~\cite{he2026tensor}, as the ground-truth medium. Images are rendered with Mitsuba, added with shot noise, read noise, and 8-bit quantization, and then processed exactly like the real captures.

\textbf{Shape through water simulations.} We likewise build a digital twin of our water-tank hardware (\cref{sec:hardware}), with the water surface replaced by time-varying perturbations following Zhan~\etal~\cite{zhan2023nerfrac} and the object by a known mesh, so that both the surface and the shape have ground truth. 

\subsection{Hardware Prototypes}
\label{sec:hardware}

\begin{figure}[t]
  \centering
  \includegraphics[width=\linewidth]{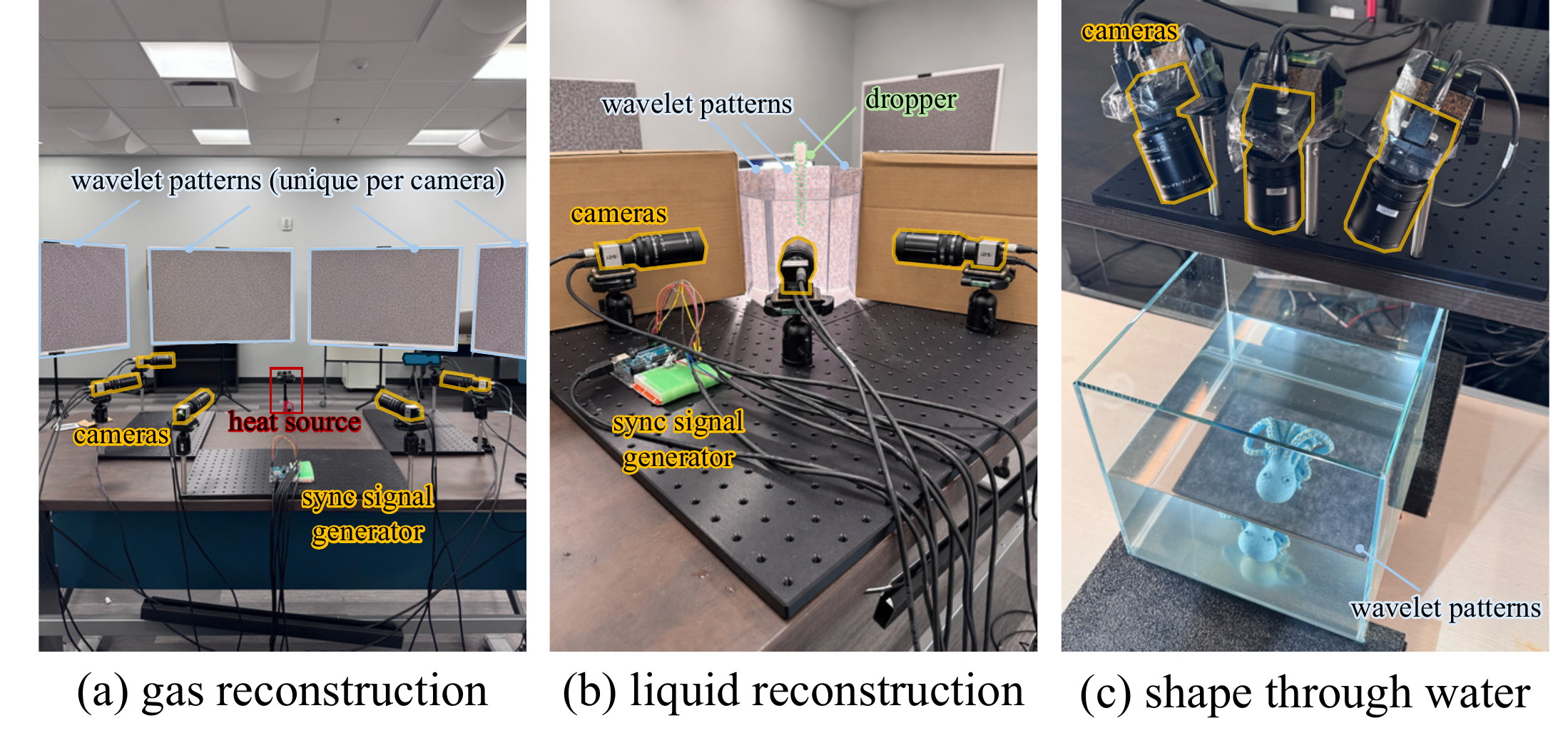}
  \caption{\textbf{Hardware prototypes.} (a)~Six synchronized cameras on an arc around a heat source, each facing a printed wavelet pattern. (b)~Three cameras around a hexagonal water tank with wavelet patterns on the opposite walls; a dropper releases hot water into the tank. (c)~Three color cameras look down through moving water at an object on the glass floor above a displayed wavelet pattern.}
  \label{fig:hardware_setup}
\end{figure}

\textbf{Schlieren tomography for air and water.} Our first setup (\cref{fig:hardware_setup}a) consists of six hardware-triggered monochrome cameras
(IDS UI-3240CP-NIR, $1280\times1024$, 30\,fps, 1\,ms exposure) on a 160° arc around a 300\,mm heated-air volume.
Each camera views its own wavelet-noise pattern, printed at 600\,dpi on a $1.5\times1.0$\,m board about 3\,m behind
the volume and lit by halogen flood lights.

For BOS through water, a second setup (\cref{fig:hardware_setup}b) places three of the same cameras 0.29\,m from a hexagonal water tank, each facing a wavelet print on the opposite wall; the reconstruction volume is a 60\,mm cube at the tank center. Calibration, board poses, and optical-flow processing for both these setups are detailed in the supplement.

\textbf{Shape through moving water.} Our final setup (\cref{fig:hardware_setup}c) has three color cameras (IDS UI-3250ML-C-HQ, $1600\times1200$, 30\,fps, 4 ms exposure) looking
down into a glass-bottomed tank with about 160\,mm of water, the object resting on its floor and waves generated by a hand-held paddle. A wavelet pattern displayed under the tank serves as the known background for recovering the waves. Cameras and the tank floor are calibrated with ChArUco targets. We also capture the same object under still water for reference in evaluation. In the supplement, we additionally test on the real data sequences released by Xiong~\etal~\cite{xiong2021inthewild}.

\section{Experimental Results}
\label{sec:experiments}

\subsection{Background-Oriented Schlieren Tomography}
\label{sec:bost}

We compare against the voxel grid of Teh~\etal~\cite{teh2022adjoint} extended to one trilinear grid per frame with smoothness priors (Teh~\etal\ + time), He~\etal~\cite{he2026tensor}, who decode HexPlane features with an MLP along straight rays, and Lu~\etal~\cite{lu2026neural}, who fit one field per frame along straight rays. He~\etal and Lu~\etal are run with their released code.

\begin{table}[t]
  \caption{\textbf{Simulated flame.} Error of the reconstructed $\Delta \eta$ against the ground truth when training on
  five, four and three of the six cameras: relative $\ell_2$ inside the plume and PSNR over the volume.}
  \centering
  \footnotesize
  \setlength{\tabcolsep}{3pt}
  \begin{tabular*}{\columnwidth}{@{\extracolsep{\fill}}lccccccr@{}}
    \toprule
    & \multicolumn{3}{c}{rel.\ $\ell_2$ $\downarrow$} & \multicolumn{3}{c}{PSNR (dB) $\uparrow$} & \\
    \cmidrule(lr){2-4}\cmidrule(lr){5-7}
    cameras & 5 & 4 & 3 & 5 & 4 & 3 & min \\
    \midrule
    Teh~\etal~\cite{teh2022adjoint}\ + time & 0.338 & 0.389 & 0.437 & 32.4 & 31.3 & 30.6 & \textbf{2} \\
    He~\etal~\cite{he2026tensor} & 0.189 & 0.227 & 0.282 & 40.0 & 36.9 & 34.8 & 35 \\
    Lu~\etal~\cite{lu2026neural} & 0.213 & 0.231 & 0.284 & 39.1 & 38.3 & 36.2 & 152 \\
    ours & \textbf{0.153} & \textbf{0.184} & \textbf{0.230} & \textbf{42.0} & \textbf{40.6} & \textbf{38.6} & 15 \\
    \bottomrule
  \end{tabular*}
  \label{tab:bos_sim}
\end{table}

\textbf{Simulated results.} On the digital twin, we compare each reconstructed field with the ground truth by its relative $\ell_2$ error inside the plume and its PSNR over the volume (\cref{tab:bos_sim}). Ours is the most accurate at every number of cameras. The grid of Teh~\etal~\cite{teh2022adjoint} fits the training cameras' views as well as ours, but reconstructs the underlying refractive field worse, demonstrating that the fitting is not enough under sparse views. The two neural baselines~\cite{he2026tensor,lu2026neural} come closer, but ours trains in less than half the time of the faster one. Residuals on the held-out cameras are in the supplement.

\textbf{Real captures.} Both gas and water captures are supervised by the optical-flow deflection of each frame against the averaged background
(\cref{sec:hardware}).

\textit{Heated air.} A real plume has no ground-truth field, so besides qualitative comparisons, we also score each method on a view not seen during training/optimization: five cameras supervise, and the sixth is held out (\cref{fig:bos_real}). The grid of Teh~\etal\ fits the five views (see supplement) but predicts noise on the sixth (\cref{fig:bos_real}), with a residual larger than the measured deflection itself. He~\etal\ predicts a blurred plume. Lu~\etal\ and ours both recover it with the lowest residuals; however, our method reconstructs in minutes while Lu~\etal\ need hours.  See supplement for more examples.

\textit{Hot water.} Hot water released into still water deflects rays about five times more than the air plume (0.61\,px against 0.12\,px rms over all rays) due to a stronger change in refractive index. Limited overlap among the three cameras makes holding out a view impractical, so we use all three for training and report the residual relative to the measured deflection in \cref{tab:bos_real_water}. Neither Teh~\etal\ + time nor our method uses the total-variation and $H^1$ priors here; both use only a prior on the sign of the index change. He~\etal\ and Lu~\etal\ leave most of the deflection unexplained. Teh~\etal\ + time and our method both fit the data: the per-frame grid fits tightest, and ours comes close at the finest lattice with a small fraction of its parameters. See the supplement for the visual reconstructions.

\begin{figure*}[t]
  \centering\footnotesize
  \setlength{\tabcolsep}{1.5pt}
  \def\plume{figures/results/real_six_plume_loo}
  \def\cam{4108779901_heldout}
  \def\tw{0.139\textwidth}                              %
  \def\barht{\dimexpr4\dimexpr\tw\relax+6pt\relax}       %
  \newcommand{\dtile}[2]{\sbox0{\includegraphics[width=\tw]{\plume/#1.png}}%
    \raisebox{\dimexpr-0.5\ht0+0.5ex\relax}{\rlap{\usebox0}\makebox[\wd0][r]{\raisebox{2.5pt}{\textcolor{white}{\scriptsize #2}}\hspace{2.5pt}}}}
  \newcommand{\vtile}[1]{\raisebox{\dimexpr-0.5\height+0.5ex\relax}{\includegraphics[height=\tw, trim=29bp 3bp 39bp 56bp, clip]{\plume/#1_volume.png}}}
  \newcommand{\rowname}[1]{\raisebox{\dimexpr-0.5\height+0.5ex\relax}[0pt][0pt]{\rotatebox{90}{\shortstack{#1}}}}
  \newcommand{\deflrow}[6]{\rowname{#1} & \dtile{#2_f030#3}{#4} & \dtile{#2_f060#3}{#5} & \dtile{#2_f090#3}{#6}}
  \newcommand{\low}[1]{\textcolor[RGB]{80,235,115}{#1}}   %
  \newcommand{\volrow}[2]{\rowname{#1} & \vtile{#2/f030} & \vtile{#2/f060} & \vtile{#2/f090}}
  \newcommand{\cbar}[5]{\raisebox{\dimexpr-0.5\dimexpr#1\dimexpr\tw\relax\relax+0.5ex\relax}[0pt][0pt]{%
    \includegraphics[width=4pt, height=\barht, trim=#3, clip]{\plume/#2.png}\hspace{1.5pt}%
    \parbox[b][\barht][s]{9pt}{\scriptsize\raggedright #4\par\vfill\rotatebox{90}{#5}\par\vfill 0}}}
  \begin{tabular}[t]{@{}cccc@{\hspace{3pt}}l@{}}
    & \multicolumn{3}{c}{(a) deflection on the held-out view} \\[2pt]
    & frame 30 & frame 60 & frame 90 \\[1pt]
    \deflrow{measured}{measured/\cam}{}{}{}{} \\ \addlinespace[1.5pt]
    \deflrow{Teh \etal\ + time\\3 min}{trilinear_tv_h1/\cam}{_predicted}{0.424}{0.368}{0.410} \\ \addlinespace[1.5pt]
    \deflrow{He \etal\\39 min}{hexplane/\cam}{_predicted}{0.322}{0.309}{0.315} \\ \addlinespace[1.5pt]
    \deflrow{Lu \etal\\650 min}{nirbos/datafit/\cam}{_predicted}{\low{\textbf{0.237}}}{0.194}{0.209} \\ \addlinespace[1.5pt]
    \deflrow{ours\\10 min}{neural_spline/\cam}{_predicted}{0.256}{\low{\textbf{0.187}}}{\low{\textbf{0.208}}}
      & \cbar{0.8}{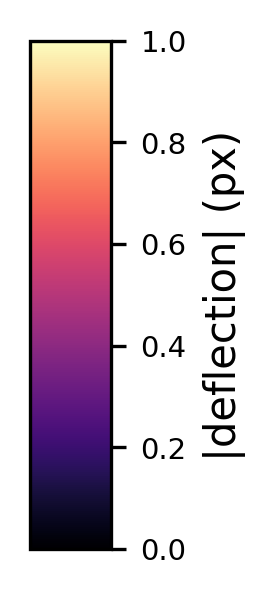}{8.16bp 12bp 40.32bp 10.8bp}{1}{$|$deflection$|$ (px)} \\
  \end{tabular}\hfill
  \begin{tabular}[t]{@{}cccc@{\hspace{3pt}}l@{}}
    & \multicolumn{3}{c}{(b) reconstructed $|\Delta \eta|$ over time} \\[2pt]
    & frame 30 & frame 60 & frame 90 \\[1pt]
    \volrow{Teh \etal\ + time}{trilinear_tv_h1} \\ \addlinespace[2pt]
    \volrow{He \etal}{hexplane} \\ \addlinespace[2pt]
    \volrow{Lu \etal}{nirbos} \\ \addlinespace[2pt]
    \volrow{ours}{neural_spline}
      & \cbar{1}{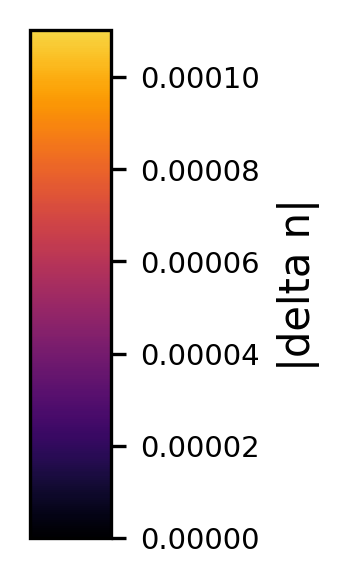}{8.16bp 12bp 57.84bp 8.16bp}{1.1}{$|\Delta \eta|$ ($\times10^{-4}$)} \\
  \end{tabular}
  \caption{\textbf{Real capture, heated-air plume, camera 6 held out.} (a) Measured and predicted deflection on the held-out view. Numbers are rms residuals against the measured deflection in px (lowest per frame in green); labels give the training time. (b) The reconstructed $|\Delta \eta|$.}
  \label{fig:bos_real}
\end{figure*}

\begin{table}[t]
  \caption{\textbf{Hot water, three cameras, all used for training.} Fit on the rays deflecting by more than 0.5\,px: $R$, the residual over
the measured deflection, and the residual over all rays. Parameters are the trainable unknowns in millions. Lu~\etal~\cite{lu2026neural} fit one field per frame; its parameters and time (15.7\,h) are for all 126 frames. Bold marks the best fit.}
  \centering
  \footnotesize
  \setlength{\tabcolsep}{3pt}
  \begin{tabular*}{\columnwidth}{@{\extracolsep{\fill}}lccccr@{}}
    \toprule
    method & lattice & param.\ (M) & $R$ & all rays (px) & min \\
    \midrule
    He~\etal~\cite{he2026tensor} & -- & 6.2 & 0.715 & 0.537 & 37 \\
    Lu~\etal~\cite{lu2026neural} & -- & 0.3 & 0.720 & 0.520 & 942 \\
    \midrule
    \multirow{3}{*}{Teh~\etal~\cite{teh2022adjoint}\ + time} & $81^3$  & 67  & 0.190 & 0.148 & 4 \\
                                                             & $97^3$  & 115 & \textbf{0.172} & \textbf{0.137} & 7 \\
                                                             & $129^3$ & 270 & 0.201 & 0.156 & 13 \\
    \midrule
    \multirow{3}{*}{ours} & $81^3$  & 5.2 & 0.252 & 0.186 & 13 \\
                          & $97^3$  & 6.6 & 0.219 & 0.165 & 19 \\
                          & $129^3$ & 9.5 & \textbf{0.190} & \textbf{0.149} & 40 \\
    \bottomrule
  \end{tabular*}
  \label{tab:bos_real_water}
\end{table}

\subsection{Shape through a moving water surface}
\label{sec:sdf}

\begin{figure*}[t]
  \centering
  \includegraphics[width=0.93\textwidth]{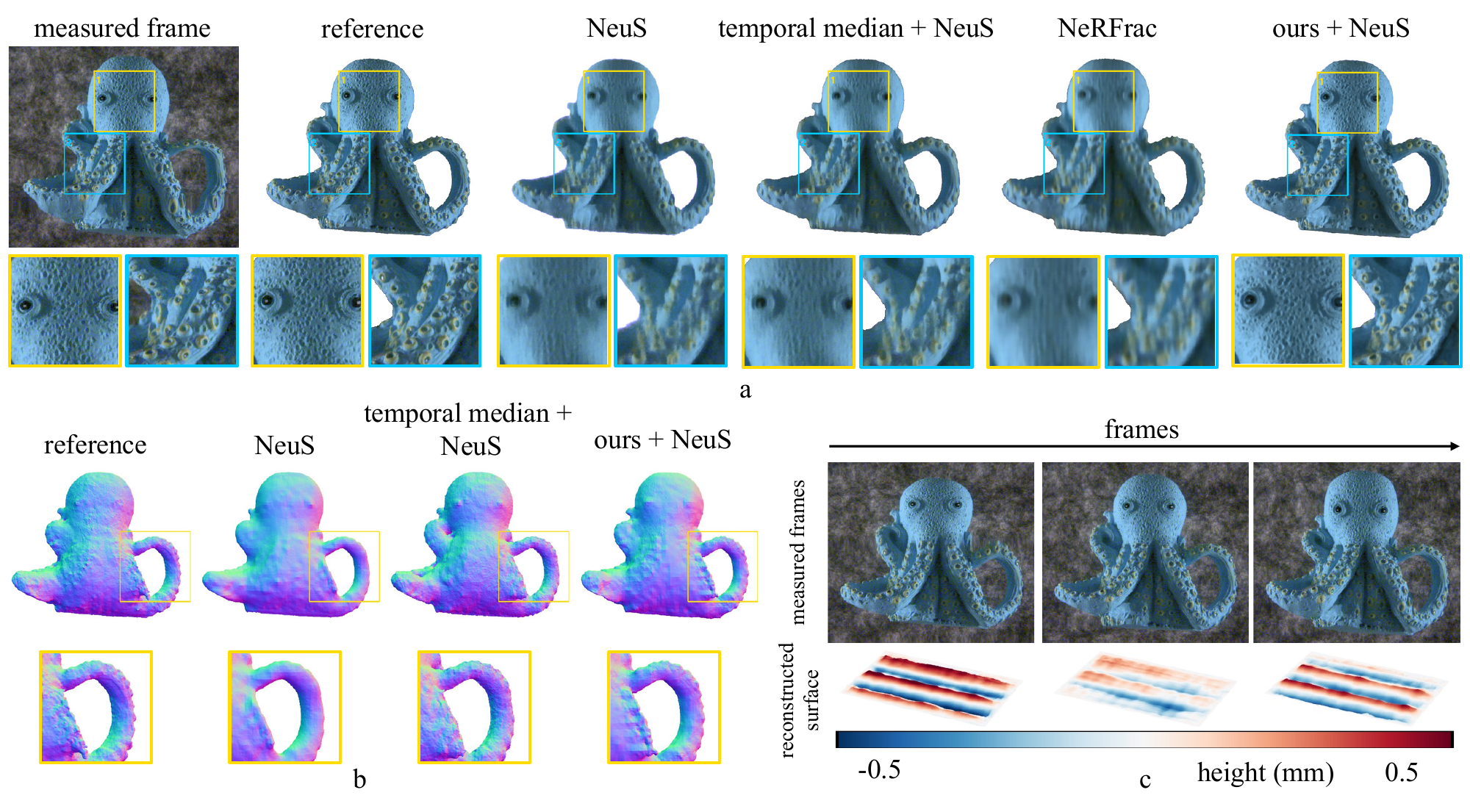}
  \caption{\textbf{Shape through a moving water surface (octopus).} (a) One of 45 frames from the middle camera, the still-water reference, and each method’s rendering. (b) Reconstructed normal maps, with still-water NeuS as reference. (c) Three consecutive frames and recovered equivalent surface heights (red above and blue below the still level).}
  \label{fig:sdf_correction}
\end{figure*}

\begin{table}[t]
  \caption{\textbf{Shape through a moving water surface.} Image metrics against the still photograph and geometry
against the still-water NeuS mesh; accuracy and completeness in the supplement.}
  \centering
  \footnotesize
  \setlength{\tabcolsep}{3pt}
  \begin{tabular*}{\columnwidth}{@{\extracolsep{\fill}}llccccc@{}}
    \toprule
    & & \multicolumn{3}{c}{Image} & \multicolumn{2}{c}{Geometry (mm)} \\
    \cmidrule(lr){3-5} \cmidrule(lr){6-7}
    & Method & PSNR$\uparrow$ & SSIM$\uparrow$ & LPIPS$\downarrow$ & Chamfer$\downarrow$ & F@1$\uparrow$ \\
    \midrule
    \multirow{4}{*}{\rotatebox{90}{Castle}}
      & NeuS~\cite{wang2021neus}       & \trd{20.77} & \snd{0.464} & \snd{0.455} & \snd{2.93} & \trd{0.272} \\
      & Median + NeuS                  & \snd{20.97} & \trd{0.444} & \trd{0.496} & \trd{4.06} & \snd{0.357} \\
      & NeRFrac~\cite{zhan2023nerfrac} & 16.13       & 0.341       & 0.525       & --         & --          \\
      & Ours + NeuS                    & \fst{23.39} & \fst{0.572} & \fst{0.303} & \fst{1.54} & \fst{0.489} \\
    \midrule
    \multirow{4}{*}{\rotatebox{90}{Octopus}}
      & NeuS~\cite{wang2021neus}       & \trd{25.69} & \trd{0.701} & \snd{0.244} & \fst{1.88} & \trd{0.457} \\
      & Median + NeuS                  & \snd{27.71} & \snd{0.739} & \trd{0.256} & \trd{2.73} & \snd{0.463} \\
      & NeRFrac~\cite{zhan2023nerfrac} & 24.50       & 0.594       & 0.281       & --         & --          \\
      & Ours + NeuS                    & \fst{29.25} & \fst{0.803} & \fst{0.186} & \snd{2.03} & \fst{0.465} \\
    \midrule
    \multirow{4}{*}{\rotatebox{90}{Shell}}
      & NeuS~\cite{wang2021neus}       & 22.11       & \snd{0.612} & \snd{0.333} & \trd{6.64} & \trd{0.137} \\
      & Median + NeuS                  & \snd{23.89} & \trd{0.603} & \trd{0.347} & \snd{1.68} & \snd{0.418} \\
      & NeRFrac~\cite{zhan2023nerfrac} & \trd{22.37} & 0.582       & 0.355       & --         & --          \\
      & Ours + NeuS                    & \fst{26.94} & \fst{0.739} & \fst{0.224} & \fst{1.19} & \fst{0.419} \\
    \bottomrule
  \end{tabular*}\\[3pt]
  {\scriptsize \colorbox{first}{\strut\hspace{1em}}~best \quad \colorbox{second}{\strut\hspace{1em}}~second \quad \colorbox{third}{\strut\hspace{1em}}~third}
  \label{tab:sdf_real}
\end{table}

We model the moving water as a thin refractive slab on our lattice, with still water of known refractive index below it. We represent the target object with NeuS~\cite{wang2021neus}. The textured pattern underneath the object turns the rays that miss the object into BOS measurements of the waves. We first fit the waves and the object together on the full frames, and then refit the object's NeuS through the recovered, frozen water. All NeuS fits, ours and the baselines, use the same losses, including an object-mask loss. We show the waves as an equivalent surface height: the vertical integral of the recovered index change over the air--water index step.

On three real objects, we recover the radiance and shape of the object and the waves above it
(\cref{fig:sdf_correction}), and compare against NeuS with the waves ignored, NeuS on frames restored by a temporal median~\cite{tian2009seeing,oreifej2011two}, and NeRFrac~\cite{zhan2023nerfrac} which uses no background pattern (\cref{tab:sdf_real}). Ours improves all image metrics and most geometric metrics. It is slower than the baselines, since it optimizes the refractive field as well as NeuS. It also works without a textured background: in the pipeline of Xiong~\etal~\cite{xiong2021inthewild}, our generator reproduces their in-the-wild surface (supplement).

\subsection{Dynamic GRIN optimization}
\label{sec:representation}
\label{sec:applications}

Finally, we show two simulated cases of strong refraction: recovering a theoretical time-varying Luneburg lens, and shaping a GRIN volume that projects two videos.

\begin{table}[t]
  \caption{\textbf{Growing Luneburg lens.} Relative $\ell_2$ error and PSNR of the reconstructed index, and wall time (min:s). Lu~\etal\ fit one field per frame. The quasi-linear row is our generator with our implementation of the straight-ray scheme of~\cite{teh2025indoor,tandi2026single}.}
  \centering
  \footnotesize
  \begin{tabular*}{\columnwidth}{@{\extracolsep{\fill}}lccr@{}}
    \toprule
    method & rel.\ $\ell_2$ & PSNR & time \\
    \midrule
    Teh~\etal~\cite{teh2022adjoint}\ + time & 0.103 & 42.0 & \textbf{4:22} \\
    He~\etal~\cite{he2026tensor} & 0.223 & 34.2 & 39:07 \\
    Lu~\etal~\cite{lu2026neural} & 0.202 & 35.8 & 144:00 \\
    \midrule
    ours, quasi-linear forward model & 0.949 & 21.6 & 19:08 \\
    ours, eikonal tracer & \textbf{0.019} & \textbf{56.2} & 6:11 \\
    \bottomrule
  \end{tabular*}
  \label{tab:luneburg}
\end{table}

\textbf{Theoretical growing Luneburg lens.}
The lens $\eta(r)=\sqrt{2-(r/R)^2}$, with $R$ growing over 50 frames, bends grazing rays by up to 1.47\, rad, so here the ray model decides the outcome (\cref{tab:luneburg}). He~\etal\ and Lu~\etal\ recover a flattened lens, and our generator with a quasi-linear forward model fails to recover it. The curved-ray grid of Teh~\etal\ + time recovers it with five times our error. Our full model reproduces the sequence in one-sixth the time of He~\etal~\cite{he2026tensor}.

\begin{figure}[ht]
  \centering
  \includegraphics[width=\linewidth]{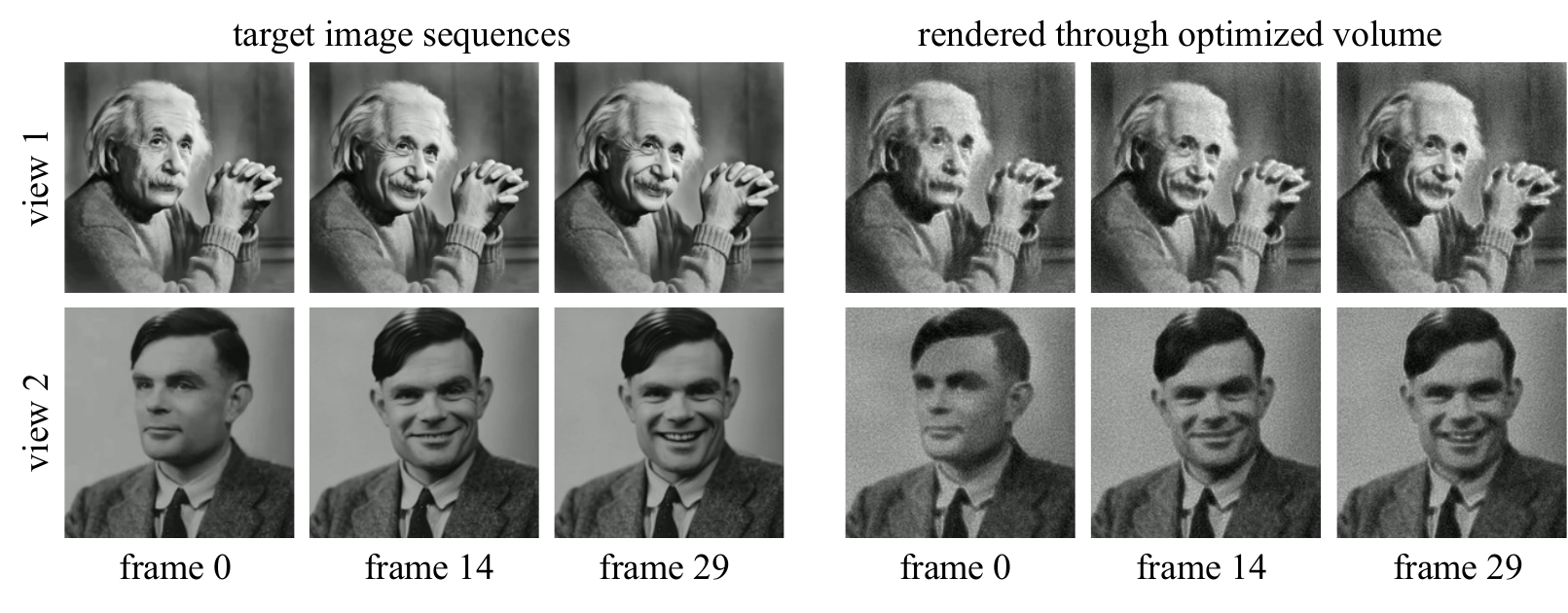}
  \caption{\textbf{Two-view dynamic caustic display.} One $65^3 \times 30$ refractive volume sends a different 30-frame clip to each of two receiving planes at right angles. Three frames of each view: targets (left) and the images the volume forms (right).}
  \label{fig:display}
\end{figure}

\textbf{Multi-view dynamic caustic display.} Acousto-optic modulation can reshape a refractive field in real time~\cite{pediredla2023megahertz}, which motivates this experiment. We optimize a single $65^3\times30$ volume so that the light crossing it forms a prescribed 30-frame clip on each of two receiving planes at right angles, extending the two-image volumes of~\cite{nimier2019mitsuba,teh2022adjoint} from images to videos. After 6000 updates (41 minutes), it displays both
clips at 25.6 and 23.2\,dB PSNR~(\cref{fig:display}).

\subsection{Ablations}
\label{sec:ablations}
We ablate the generator, the interpolation, and the number of training cameras; the tables are in the supplement. Without the generator, a directly optimized B-spline grid with the same tracer fits the training views more tightly but generalizes worse: its error is twice ours on the simulated flame and eight times ours on the lens, and its held-out residual on heated air is 0.334 against 0.213\, px. Using the same generator architecture, we try quadratic and trilinear interpolation, which raise the held-out residual on heated air by 3\% and 7\% and the error on the lens by 18\% and 68\%, and trilinear leaves grid-aligned streaks on hot water. With three training cameras, ours predicts the held-out views of the flame as well as He~\etal~\cite{he2026tensor} does with five views.

\section{Limitations and Conclusion}
\label{sec:conclusion}

\paragraph{Limitations.}
Our real BOS captures are all weakly refracting ($|\Delta\eta|\lesssim10^{-3}$), and we show strong refraction only in simulation, partly because optical flow fails when refraction blurs or folds the background. Validating the strong regime needs more robust deflection measurements, such as periodic or phase-shifted backgrounds~\cite{wildeman2018real,vinnichenko2025background}. Our lattice generation is dense, which limits resolution to about 129 nodes per axis on one 4090 GPU. Time is interpolated linearly, without a flow model. Our forward model is purely refractive: it ignores absorption, scattering, and emission, so flames, smoke, and turbid water are out of scope.

\paragraph{Conclusion.} We presented Eikonal Splines, in which a feature-plane network generates the coefficients of a cubic B-spline, and rays are traced and differentiated through the spline alone. With few cameras, the generated lattice generalizes to unseen views where directly optimized grids do not, and it trains several times faster than the neural baselines. It serves BOS tomography in air and water, shape through moving water, and the design of time-varying GRIN optics.
{
    \small
    \bibliographystyle{ieeenat_fullname}
    \bibliography{main}

\begin{thebibliography}{75}
\providecommand{\natexlab}[1]{#1}
\providecommand{\url}[1]{\texttt{#1}}
\expandafter\ifx\csname urlstyle\endcsname\relax
  \providecommand{\doi}[1]{doi: #1}\else
  \providecommand{\doi}{doi: \begingroup \urlstyle{rm}\Url}\fi

\bibitem[Ament et~al.(2014)Ament, Bergmann, and Weiskopf]{ament2014refractive}
M. Ament, C. Bergmann, and D. Weiskopf.
\newblock Refractive radiative transfer equation.
\newblock \emph{ACM Transactions on Graphics}, 33\penalty0 (2), 2014.

\bibitem[Atcheson et~al.(2008)Atcheson, Ihrke, Heidrich, Tevs, Bradley, Magnor, and Seidel]{atcheson2008time}
B. Atcheson, I. Ihrke, W. Heidrich, A. Tevs, D. Bradley, M. Magnor, and H.-P. Seidel.
\newblock Time-resolved {3D} capture of non-stationary gas flows.
\newblock \emph{ACM Transactions on Graphics}, 27\penalty0 (5), 2008.

\bibitem[Bemana et~al.(2022)Bemana, Myszkowski, Revall~Frisvad, Seidel, and Ritschel]{bemana2022eikonal}
Mojtaba Bemana, Karol Myszkowski, Jeppe Revall~Frisvad, Hans-Peter Seidel, and Tobias Ritschel.
\newblock Eikonal fields for refractive novel-view synthesis.
\newblock In \emph{ACM SIGGRAPH 2022 Conference Proceedings}, 2022.

\bibitem[Cai et~al.(2021)Cai, Wang, Fuest, Jeon, Gray, and Karniadakis]{cai2021flow}
S. Cai, Z. Wang, F. Fuest, Y.~J. Jeon, C. Gray, and G.~E. Karniadakis.
\newblock Flow over an espresso cup: inferring {3-D} velocity and pressure fields from tomographic background oriented schlieren via physics-informed neural networks.
\newblock \emph{Journal of Fluid Mechanics}, 915, 2021.

\bibitem[Cao and Johnson(2023)]{cao2023hexplane}
Ang Cao and Justin Johnson.
\newblock {HexPlane}: A fast representation for dynamic scenes.
\newblock In \emph{CVPR}, 2023.

\bibitem[Chen et~al.(2018)Chen, Rubanova, Bettencourt, and Duvenaud]{chen2018neural}
Ricky T.~Q. Chen, Yulia Rubanova, Jesse Bettencourt, and David Duvenaud.
\newblock Neural ordinary differential equations.
\newblock In \emph{Advances in Neural Information Processing Systems}, 2018.

\bibitem[Dalziel et~al.(2000)Dalziel, Hughes, and Sutherland]{dalziel2000whole}
S.~B. Dalziel, G.~O. Hughes, and B.~R. Sutherland.
\newblock Whole-field density measurements by `synthetic schlieren'.
\newblock \emph{Experiments in Fluids}, 28\penalty0 (4):\penalty0 322--335, 2000.

\bibitem[Dylla-Spears et~al.(2020)Dylla-Spears, Yee, Sasan, Nguyen, Dudukovic, Ortega, Johnson, Herrera, Ryerson, and Wong]{dyllaspears2020printed}
Rebecca Dylla-Spears, Timothy~D. Yee, Koroush Sasan, Du~T. Nguyen, Nikola~A. Dudukovic, Jason~M. Ortega, Michael~A. Johnson, Oscar~D. Herrera, Frederick~J. Ryerson, and Lana~L. Wong.
\newblock 3d printed gradient index glass optics.
\newblock \emph{Science Advances}, 6\penalty0 (47):\penalty0 eabc7429, 2020.

\bibitem[Efros et~al.(2004)Efros, Isler, Shi, and Visontai]{efros2004seeing}
Alexei~A. Efros, Volkan Isler, Jianbo Shi, and Mirk{\'o} Visontai.
\newblock Seeing through water.
\newblock In \emph{Advances in Neural Information Processing Systems (NIPS)}, pages 393--400, 2004.

\bibitem[Fridovich-Keil et~al.(2023)Fridovich-Keil, Meanti, Warburg, Recht, and Kanazawa]{fridovichkeil2023kplanes}
Sara Fridovich-Keil, Giacomo Meanti, Frederik~Rahb{\ae}k Warburg, Benjamin Recht, and Angjoo Kanazawa.
\newblock {K-Planes}: Explicit radiance fields in space, time, and appearance.
\newblock In \emph{CVPR}, 2023.

\bibitem[Goldhahn and Seume(2007)]{goldhahn2007background}
E. Goldhahn and J. Seume.
\newblock The background oriented schlieren technique: sensitivity, accuracy, resolution and application to a three-dimensional density field.
\newblock \emph{Experiments in Fluids}, 43:\penalty0 241--249, 2007.

\bibitem[G{\'o}mez-Reino et~al.(2002)G{\'o}mez-Reino, P{\'e}rez, and Bao]{gomezreino2002gradient}
Carlos G{\'o}mez-Reino, Mar{\'i}a~Victoria P{\'e}rez, and Carmen Bao.
\newblock \emph{Gradient-Index Optics: Fundamentals and Applications}.
\newblock Springer, Berlin, 2002.

\bibitem[Grauer and Steinberg(2020)]{grauer2020fast}
S.~J. Grauer and A.~M. Steinberg.
\newblock Fast and robust volumetric refractive index measurement by unified background-oriented schlieren tomography.
\newblock \emph{Experiments in Fluids}, 61\penalty0 (80), 2020.

\bibitem[Hadadpour et~al.(2022)Hadadpour, Xu, Pang, Bai, and Jangi]{HADADPOUR2022112082}
Ahmad Hadadpour, Shijie Xu, Kar~Mun Pang, Xue-Song Bai, and Mehdi Jangi.
\newblock Effects of pre-injection on ignition, combustion and emissions of spray under engine-like conditions.
\newblock \emph{Combustion and Flame}, 241:\penalty0 112082, 2022.

\bibitem[He et~al.(2025)He, Zheng, Xu, Liu, Peng, Liu, and Cai]{he2024neural}
Yuanzhe He, Yutao Zheng, Shijie Xu, Chang Liu, Di Peng, Yingzheng Liu, and Weiwei Cai.
\newblock Neural refractive index field: Unlocking the potential of background-oriented schlieren tomography in volumetric flow visualization.
\newblock \emph{Physics of Fluids}, 37\penalty0 (1):\penalty0 017143, 2025.

\bibitem[He et~al.(2026)He, Zheng, Xu, Liu, Liu, and Cai]{he2026tensor}
Y. He, Y. Zheng, S. Xu, N. Liu, Y. Liu, and W. Cai.
\newblock Tensor decomposition-based four-dimensional background-oriented schlieren tomography for high-speed, high-fidelity flow field reconstruction.
\newblock \emph{ACM Transactions on Graphics}, 45\penalty0 (5):\penalty0 167:1--167:19, 2026.

\bibitem[Hecht(2017)]{hecht2017optics}
Eugene Hecht.
\newblock \emph{Optics}.
\newblock Pearson, Boston, 5th edition, 2017.

\bibitem[Higuchi et~al.(2020)Higuchi, Sakaue, and Sato]{higuchi2020recovering}
Takahiro Higuchi, Fumihiko Sakaue, and Jun Sato.
\newblock Recovering 3d structure of nonuniform refractive space.
\newblock In \emph{Proceedings of VISAPP}, pages 654--663, 2020.

\bibitem[Hu et~al.(2024)Hu, Yang, Zhang, Wang, and Li]{hu2024reconstruction}
W. Hu, L. Yang, Y. Zhang, P. Wang, and J. Li.
\newblock Reconstruction refinement of hybrid background-oriented schlieren tomography.
\newblock \emph{Physics of Fluids}, 36\penalty0 (2):\penalty0 023618, 2024.

\bibitem[Ihrke et~al.(2007)Ihrke, Ziegler, Tevs, Theobalt, Magnor, and Seidel]{ihrke2007eikonal}
Ivo Ihrke, Gernot Ziegler, Art Tevs, Christian Theobalt, Marcus Magnor, and Hans-Peter Seidel.
\newblock Eikonal rendering: efficient light transport in refractive objects.
\newblock \emph{ACM Trans. Graph.}, 26\penalty0 (3):\penalty0 59–es, 2007.

\bibitem[Jakob et~al.(2022)Jakob, Speierer, Roussel, and Vicini]{Jakob2020DrJit}
Wenzel Jakob, Sébastien Speierer, Nicolas Roussel, and Delio Vicini.
\newblock Dr.jit: A just-in-time compiler for differentiable rendering.
\newblock \emph{Transactions on Graphics (Proceedings of SIGGRAPH)}, 41\penalty0 (4), 2022.

\bibitem[James et~al.(2019)James, Agrawal, and Rajwade]{james2019restoration}
Jerin~Geo James, Pranay Agrawal, and Ajit Rajwade.
\newblock Restoration of non-rigidly distorted underwater images using a combination of compressive sensing and local polynomial image representations.
\newblock In \emph{IEEE/CVF International Conference on Computer Vision (ICCV)}, pages 7839--7848, 2019.

\bibitem[Jordt-Sedlazeck and Koch(2013)]{jordt2013refractive}
Anne Jordt-Sedlazeck and Reinhard Koch.
\newblock Refractive structure-from-motion on underwater images.
\newblock In \emph{IEEE International Conference on Computer Vision (ICCV)}, pages 57--64, 2013.

\bibitem[Kroeger et~al.(2016)Kroeger, Timofte, Dai, and Van~Gool]{kroeger2016fast}
Till Kroeger, Radu Timofte, Dengxin Dai, and Luc Van~Gool.
\newblock Fast optical flow using dense inverse search.
\newblock In \emph{Computer Vision -- ECCV 2016}, pages 471--488, Cham, 2016. Springer International Publishing.

\bibitem[Kutulakos and Steger(2008)]{kutulakos2008theory}
Kiriakos~N. Kutulakos and Eron Steger.
\newblock A theory of refractive and specular 3d shape by light-path triangulation.
\newblock \emph{International Journal of Computer Vision}, 76\penalty0 (1):\penalty0 13--29, 2008.

\bibitem[Li et~al.(2024)Li, Meng, Xiong, Jia, Pan, and Wang]{li2024neural}
J. Li, X. Meng, Y. Xiong, T. Jia, C. Pan, and J. Wang.
\newblock Neural deflection field for sparse-view tomographic background-oriented schlieren.
\newblock \emph{Physics of Fluids}, 36\penalty0 (12), 2024.

\bibitem[Li et~al.(2021)Li, Thapa, Whyte, Reed, Jayasuriya, and Ye]{li2021unsupervised}
Nianyi Li, Simron Thapa, Cameron Whyte, Albert~W. Reed, Suren Jayasuriya, and Jinwei Ye.
\newblock Unsupervised non-rigid image distortion removal via grid deformation.
\newblock In \emph{IEEE/CVF International Conference on Computer Vision (ICCV)}, pages 2522--2532, 2021.

\bibitem[Li and Mueller(2005)]{li2005spline}
Shengying Li and Klaus Mueller.
\newblock Spline-based gradient filters for high-quality refraction computations in discrete datasets.
\newblock In \emph{Eurographics / IEEE VGTC Symposium on Visualization (EuroVis)}, 2005.

\bibitem[Li et~al.(2018)Li, Murez, Kriegman, Ramamoorthi, and Chandraker]{li2018water}
Zhengqin Li, Zak Murez, David Kriegman, Ravi Ramamoorthi, and Manmohan Chandraker.
\newblock Learning to see through turbulent water.
\newblock In \emph{IEEE Winter Conference on Applications of Computer Vision (WACV)}, pages 512--520, 2018.

\bibitem[Lian et~al.(2023)Lian, Li, Cong, Li, Zhang, and Kwong]{lian2023watermask}
Shijie Lian, Hua Li, Runmin Cong, Suqi Li, Wei Zhang, and Sam Kwong.
\newblock Watermask: Instance segmentation for underwater imagery.
\newblock In \emph{IEEE/CVF International Conference on Computer Vision (ICCV)}, pages 1305--1315, 2023.

\bibitem[Liang et~al.(2022)Liang, Sun, and Vijaykumar]{liang2022coordx}
Ruofan Liang, Hongyi Sun, and Nandita Vijaykumar.
\newblock {CoordX}: Accelerating implicit neural representation with a split {MLP} architecture.
\newblock In \emph{International Conference on Learning Representations (ICLR)}, 2022.

\bibitem[Lu et~al.(2026)Lu, Hu, Liao, Wang, Zhang, and Li]{lu2026neural}
Xinyi Lu, Wei Hu, Zizhou Liao, Zheng Wang, Yue Zhang, and Jingxuan Li.
\newblock Neural refractive index primitives for flame field reconstruction using background-oriented schlieren.
\newblock \emph{Combustion and Flame}, 290:\penalty0 115082, 2026.

\bibitem[Meier(2002)]{meier2002computerized}
G.~E.~A. Meier.
\newblock Computerized background-oriented schlieren.
\newblock \emph{Experiments in Fluids}, 33:\penalty0 181--187, 2002.

\bibitem[Mildenhall et~al.(2020)Mildenhall, Srinivasan, Tancik, Barron, Ramamoorthi, and Ng]{mildenhall2020nerf}
Ben Mildenhall, Pratul~P. Srinivasan, Matthew Tancik, Jonathan~T. Barron, Ravi Ramamoorthi, and Ren Ng.
\newblock Nerf: Representing scenes as neural radiance fields for view synthesis.
\newblock In \emph{ECCV}, 2020.

\bibitem[Molnar and Grauer(2025)]{molnar2025time}
J.~P. Molnar and S.~J. Grauer.
\newblock Algorithm for time-resolved background-oriented schlieren tomography applied to high-speed flows.
\newblock In \emph{Proc. AIAA SciTech Forum}, 2025.

\bibitem[Molnar et~al.(2023)Molnar, Venkatakrishnan, Schmidt, Sipkens, and Grauer]{molnar2023estimating}
J.~P. Molnar, L. Venkatakrishnan, B.~E. Schmidt, T.~A. Sipkens, and S.~J. Grauer.
\newblock Estimating density, velocity, and pressure fields in supersonic flows using physics-informed {BOS}.
\newblock \emph{Experiments in Fluids}, 64, 2023.

\bibitem[Morris and Kutulakos(2011)]{morris2011dynamic}
Nigel J.~W. Morris and Kiriakos~N. Kutulakos.
\newblock Dynamic refraction stereo.
\newblock \emph{IEEE Transactions on Pattern Analysis and Machine Intelligence}, 33\penalty0 (8):\penalty0 1518--1531, 2011.

\bibitem[M{\"u}ller et~al.(2021)M{\"u}ller, Rousselle, Nov{\'a}k, and Keller]{mueller2021radiance}
Thomas M{\"u}ller, Fabrice Rousselle, Jan Nov{\'a}k, and Alexander Keller.
\newblock Real-time neural radiance caching for path tracing.
\newblock \emph{ACM Transactions on Graphics}, 40\penalty0 (4), 2021.

\bibitem[M{\"u}ller et~al.(2022)M{\"u}ller, Evans, Schied, and Keller]{mueller2022instant}
Thomas M{\"u}ller, Alex Evans, Christoph Schied, and Alexander Keller.
\newblock Instant neural graphics primitives with a multiresolution hash encoding.
\newblock \emph{ACM Transactions on Graphics}, 41\penalty0 (4), 2022.

\bibitem[Murase(1992)]{murase1992surface}
Hiroshi Murase.
\newblock Surface shape reconstruction of a nonrigid transparent object using refraction and motion.
\newblock \emph{IEEE Transactions on Pattern Analysis and Machine Intelligence}, 14\penalty0 (10):\penalty0 1045--1052, 1992.

\bibitem[Nicolas et~al.(2016)Nicolas, Todoroff, Plyer, Le~Besnerais, Donjat, Micheli, Champagnat, Cornic, and Le~Sant]{nicolas2016direct}
F. Nicolas, V. Todoroff, A. Plyer, G. Le~Besnerais, D. Donjat, F. Micheli, F. Champagnat, P. Cornic, and Y. Le~Sant.
\newblock A direct approach for instantaneous {3D} density field reconstruction from background-oriented schlieren ({BOS}) measurements.
\newblock \emph{Experiments in Fluids}, 57, 2016.

\bibitem[Nimier-David et~al.(2019)Nimier-David, Vicini, Zeltner, and Jakob]{nimier2019mitsuba}
M. Nimier-David, D. Vicini, T. Zeltner, and W. Jakob.
\newblock Mitsuba 2: A retargetable forward and inverse renderer.
\newblock \emph{ACM Transactions on Graphics}, 38\penalty0 (6):\penalty0 203:1--203:17, 2019.

\bibitem[Oreifej et~al.(2011)Oreifej, Shu, Pace, and Shah]{oreifej2011two}
Omar Oreifej, Guang Shu, Teresa Pace, and Mubarak Shah.
\newblock A two-stage reconstruction approach for seeing through water.
\newblock In \emph{IEEE Conference on Computer Vision and Pattern Recognition (CVPR)}, 2011.

\bibitem[Oreifej et~al.(2013)Oreifej, Li, and Shah]{oreifej2013simultaneous}
Omar Oreifej, Xin Li, and Mubarak Shah.
\newblock Simultaneous video stabilization and moving object detection in turbulence.
\newblock \emph{IEEE Transactions on Pattern Analysis and Machine Intelligence}, 35\penalty0 (2):\penalty0 450--462, 2013.

\bibitem[Papas et~al.(2011)Papas, Jarosz, Jakob, Rusinkiewicz, Matusik, and Weyrich]{papas2011goal}
M. Papas, W. Jarosz, W. Jakob, S. Rusinkiewicz, W. Matusik, and T. Weyrich.
\newblock Goal-based caustics.
\newblock \emph{Computer Graphics Forum}, 30\penalty0 (2):\penalty0 503--511, 2011.

\bibitem[Pediredla et~al.(2020)Pediredla, Chalmiani, Scopelliti, Chamanzar, Narasimhan, and Gkioulekas]{pediredla2020path}
A. Pediredla, Y.~K. Chalmiani, M.~G. Scopelliti, M. Chamanzar, S. Narasimhan, and I. Gkioulekas.
\newblock Path tracing estimators for refractive radiative transfer.
\newblock \emph{ACM Transactions on Graphics}, 39\penalty0 (6), 2020.

\bibitem[Pediredla et~al.(2023)Pediredla, Narasimhan, Chamanzar, and Gkioulekas]{pediredla2023megahertz}
A. Pediredla, S.~G. Narasimhan, M. Chamanzar, and I. Gkioulekas.
\newblock Megahertz light steering without moving parts.
\newblock In \emph{Proc. IEEE/CVF Conference on Computer Vision and Pattern Recognition}, 2023.

\bibitem[Qin et~al.(2024)Qin, Saha, Chung, Jayasuriya, Ye, and Li]{qin2024unsupervised}
Dehao Qin, Ripon~Kumar Saha, Woojeh Chung, Suren Jayasuriya, Jinwei Ye, and Nianyi Li.
\newblock Unsupervised moving object segmentation with atmospheric turbulence.
\newblock In \emph{European Conference on Computer Vision (ECCV)}, pages 18--37. Springer, 2024.

\bibitem[Raffel(2015)]{raffel2015background}
M. Raffel.
\newblock Background-oriented schlieren ({BOS}) techniques.
\newblock \emph{Experiments in Fluids}, 56\penalty0 (3):\penalty0 60, 2015.

\bibitem[Raffel et~al.(2000)Raffel, Richard, and Meier]{raffel2000applicability}
M. Raffel, H. Richard, and G.~E.~A. Meier.
\newblock On the applicability of background oriented optical tomography for large scale aerodynamic investigations.
\newblock \emph{Experiments in Fluids}, 28\penalty0 (5):\penalty0 477--481, 2000.

\bibitem[Raissi et~al.(2019)Raissi, Perdikaris, and Karniadakis]{raissi2019physics}
M. Raissi, P. Perdikaris, and G.~E. Karniadakis.
\newblock Physics-informed neural networks: A deep learning framework for solving forward and inverse problems involving nonlinear partial differential equations.
\newblock \emph{Journal of Computational Physics}, 378:\penalty0 686--707, 2019.

\bibitem[Saha et~al.(2024)Saha, Qin, Li, Ye, and Jayasuriya]{Saha_2024_CVPR}
Ripon~Kumar Saha, Dehao Qin, Nianyi Li, Jinwei Ye, and Suren Jayasuriya.
\newblock Turb-seg-res: A segment-then-restore pipeline for dynamic videos with atmospheric turbulence.
\newblock In \emph{Proceedings of the IEEE/CVF Conference on Computer Vision and Pattern Recognition (CVPR)}, pages 25286--25296, 2024.

\bibitem[Schwartzburg et~al.(2014)Schwartzburg, Testuz, Tagliasacchi, and Pauly]{schwartzburg2014high}
Y. Schwartzburg, R. Testuz, A. Tagliasacchi, and M. Pauly.
\newblock High-contrast computational caustic design.
\newblock \emph{ACM Transactions on Graphics}, 33\penalty0 (4):\penalty0 74:1--74:11, 2014.

\bibitem[Settles and Hargather(2017)]{settles2017review}
G.~S. Settles and M.~J. Hargather.
\newblock A review of recent developments in schlieren and shadowgraph techniques.
\newblock \emph{Measurement Science and Technology}, 28\penalty0 (4), 2017.

\bibitem[Sharma et~al.(1982)Sharma, Kumar, and Ghatak]{Sharma:82}
Anurag Sharma, D.~Vizia Kumar, and A.~K. Ghatak.
\newblock Tracing rays through graded-index media: a new method.
\newblock \emph{Appl. Opt.}, 21\penalty0 (6):\penalty0 984--987, 1982.

\bibitem[Sirikonda et~al.(2026)Sirikonda, Chakravarthula, Gkioulekas, and Pediredla]{sirikonda2025structured}
Dhawal Sirikonda, Praneeth Chakravarthula, Ioannis Gkioulekas, and Adithya Pediredla.
\newblock Structured light with a million light planes per second.
\newblock \emph{IEEE Transactions on Pattern Analysis and Machine Intelligence}, 48\penalty0 (10):\penalty0 11261--11272, 2026.

\bibitem[Tandi et~al.(2026)Tandi, Ali, Rapp, and Mansour]{tandi2026single}
K. Tandi, W.~H. Ali, J. Rapp, and H. Mansour.
\newblock Single view camera-based dynamic airflow sensing.
\newblock In \emph{IEEE Int. Conf. Acoustics, Speech and Signal Processing (ICASSP)}, 2026.

\bibitem[Teh et~al.(2022)Teh, O'Toole, and Gkioulekas]{teh2022adjoint}
A. Teh, M. O'Toole, and I. Gkioulekas.
\newblock Adjoint nonlinear ray tracing.
\newblock \emph{ACM Transactions on Graphics}, 41\penalty0 (4), 2022.

\bibitem[Teh et~al.(2025)Teh, Ali, Rapp, and Mansour]{teh2025indoor}
A. Teh, W.~H. Ali, J. Rapp, and H. Mansour.
\newblock Indoor airflow imaging using physics-informed schlieren tomography.
\newblock In \emph{IEEE Int. Conf. Acoustics, Speech and Signal Processing (ICASSP)}, 2025.

\bibitem[Thapa et~al.(2021)Thapa, Li, and Ye]{thapa2021learning}
Simron Thapa, Nianyi Li, and Jinwei Ye.
\newblock Learning to remove refractive distortions from underwater images.
\newblock In \emph{IEEE/CVF International Conference on Computer Vision (ICCV)}, pages 5007--5016, 2021.

\bibitem[Tian and Narasimhan(2009)]{tian2009seeing}
Yuandong Tian and Srinivasa~G. Narasimhan.
\newblock Seeing through water: Image restoration using model-based tracking.
\newblock In \emph{IEEE International Conference on Computer Vision (ICCV)}, 2009.

\bibitem[Tillet et~al.(2019)Tillet, Kung, and Cox]{tillet2019triton}
Philippe Tillet, H.~T. Kung, and David Cox.
\newblock Triton: An intermediate language and compiler for tiled neural network computations.
\newblock In \emph{Proceedings of the 3rd ACM SIGPLAN International Workshop on Machine Learning and Programming Languages}, 2019.

\bibitem[Treibitz et~al.(2012)Treibitz, Schechner, Kunz, and Singh]{treibitz2012flat}
Tali Treibitz, Yoav~Y. Schechner, Clayton Kunz, and Hanumant Singh.
\newblock Flat refractive geometry.
\newblock \emph{IEEE Transactions on Pattern Analysis and Machine Intelligence}, 34\penalty0 (1):\penalty0 51--65, 2012.

\bibitem[Venkatakrishnan and Meier(2004)]{venkatakrishnan2004density}
L. Venkatakrishnan and G.~E.~A. Meier.
\newblock Density measurements using the background oriented schlieren technique.
\newblock \emph{Experiments in Fluids}, 37\penalty0 (2):\penalty0 237--247, 2004.

\bibitem[Vinnichenko et~al.(2025)Vinnichenko, Pushtaev, Rudenko, Plaksina, and Uvarov]{vinnichenko2025background}
N.~A. Vinnichenko, A.~V. Pushtaev, Y.~K. Rudenko, Y.~Y. Plaksina, and A.~V. Uvarov.
\newblock Background-oriented schlieren with image processing based on phase-shifting profilometry.
\newblock \emph{Experiments in Fluids}, 66:\penalty0 47, 2025.

\bibitem[Wang et~al.(2021)Wang, Liu, Liu, Theobalt, Komura, and Wang]{wang2021neus}
Peng Wang, Lingjie Liu, Yuan Liu, Christian Theobalt, Taku Komura, and Wenping Wang.
\newblock {NeuS}: Learning neural implicit surfaces by volume rendering for multi-view reconstruction.
\newblock In \emph{Advances in Neural Information Processing Systems (NeurIPS)}, 2021.

\bibitem[Wildeman(2018)]{wildeman2018real}
S. Wildeman.
\newblock Real-time quantitative schlieren imaging by fast {F}ourier demodulation of a checkered backdrop.
\newblock \emph{Experiments in Fluids}, 59\penalty0 (6):\penalty0 97, 2018.

\bibitem[Xiong and Heidrich(2021)]{xiong2021inthewild}
Jinhui Xiong and Wolfgang Heidrich.
\newblock In-the-wild single camera {3D} reconstruction through moving water surfaces.
\newblock In \emph{IEEE/CVF International Conference on Computer Vision (ICCV)}, 2021.

\bibitem[Zhan et~al.(2023)Zhan, Nobuhara, Nishino, and Zheng]{zhan2023nerfrac}
Yifan Zhan, Shohei Nobuhara, Ko Nishino, and Yinqiang Zheng.
\newblock {NeRFrac}: Neural radiance fields through refractive surface.
\newblock In \emph{IEEE/CVF International Conference on Computer Vision (ICCV)}, 2023.

\bibitem[Zhang et~al.(2021)Zhang, Srinivasan, Deng, Debevec, Freeman, and Barron]{zhang2021nerfactor}
Xiuming Zhang, Pratul~P. Srinivasan, Boyang Deng, Paul Debevec, William~T. Freeman, and Jonathan~T. Barron.
\newblock Nerfactor: neural factorization of shape and reflectance under an unknown illumination.
\newblock \emph{ACM Trans. Graph.}, 40\penalty0 (6), 2021.

\bibitem[Zhang et~al.(2024)Zhang, Chimitt, Chi, Mao, and Chan]{zhang2024spatio}
Xingguang Zhang, Nicholas Chimitt, Yiheng Chi, Zhiyuan Mao, and Stanley~H. Chan.
\newblock Spatio-temporal turbulence mitigation: A translational perspective.
\newblock In \emph{IEEE/CVF Conference on Computer Vision and Pattern Recognition (CVPR)}, pages 2889--2899, 2024.

\bibitem[Zhao et~al.(2024)Zhao, Levis, Connor, Srinivasan, and Bouman]{zhao2024single}
B. Zhao, A. Levis, L. Connor, P.~P. Srinivasan, and K.~L. Bouman.
\newblock Single view refractive index tomography with neural fields.
\newblock In \emph{IEEE Conf. Comput. Vis. Pattern Recog.}, 2024.

\bibitem[Zheng et~al.(2022)Zheng, Ramasinghe, Li, and Lucey]{zheng2022trading}
Jianqiao Zheng, Sameera Ramasinghe, Xueqian Li, and Simon Lucey.
\newblock Trading positional complexity vs.\ deepness in coordinate networks.
\newblock In \emph{European Conference on Computer Vision (ECCV)}, 2022.

\bibitem[Zhou et~al.(2026)Zhou, Hu, Duan, Xu, and Shi]{zhou2026eventbost}
Xinyu Zhou, Shihao Hu, Peiqi Duan, Chao Xu, and Boxin Shi.
\newblock Event-based sparse-view background-oriented schlieren tomography.
\newblock In \emph{Computer Vision -- ECCV 2026}, pages 324--342, Cham, 2026. Springer Nature Switzerland.

\bibitem[Zhu and Milanfar(2013)]{zhu2013removing}
Xiang Zhu and Peyman Milanfar.
\newblock Removing atmospheric turbulence via space-invariant deconvolution.
\newblock \emph{IEEE Transactions on Pattern Analysis and Machine Intelligence}, 35\penalty0 (1):\penalty0 157--170, 2013.

\end{thebibliography}
}

\clearpage
\appendix
\twocolumn[{%
  \centering
  {\Large \textbf{\thetitle}\\ \vspace{0.5em}Supplementary Material\\ \vspace{1.0em}}
  \captionsetup{type=figure}
  \includegraphics[width=\textwidth]{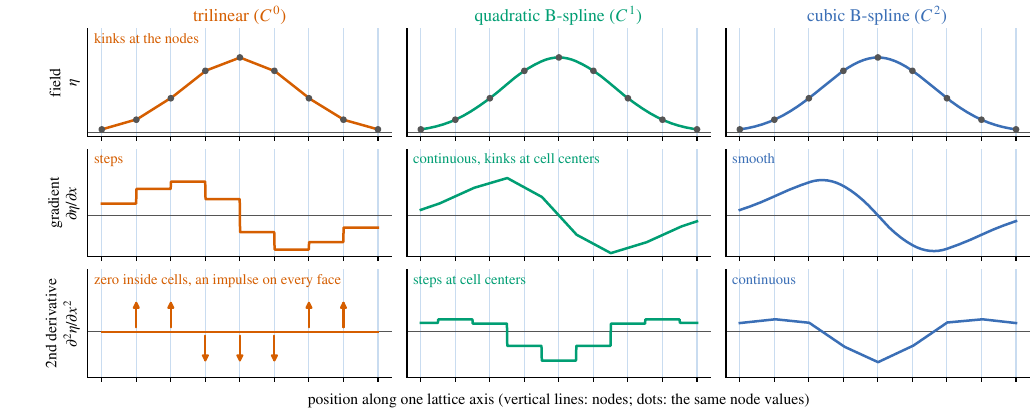}
  \caption{\textbf{Derivatives of the three interpolations along one lattice axis}, for the same node
  values. The forward tracer reads the gradient and the adjoint the second derivative. Trilinear: the gradient is a
  step function and the second derivative vanishes inside every cell, with an impulse on each face. Quadratic
  B-spline: the gradient is continuous and the second derivative is a step function. Cubic B-spline: both are
  continuous.}
  \label{fig:supp_ladder}
  \vspace{1.5em}
}]

In this supplemental material, we present additional details, derivations, ablation studies, and simulated/real reconstructions for our method. Please refer to the main paper as needed while reading through each section of this supplemental material.  The supplemental videos, code, and data will be made available shortly.

\section{The cubic B-spline basis and its derivatives}
\label{sec:supp_basis}

For our method (described in \cref{sec:method} of the main paper), we utilize a spline representation to estimate the unknown time-varying refractive media. We chose cubic B-splines because they generalize better to unseen views
in our ablations. Our forward ray tracing uses the spatial gradient of the
refractive field, and its adjoint also uses the Hessian
(\cref{eq:integrator,eq:hessian} in the main paper). As we show in \cref{fig:supp_ladder,tab:supp_basis}, the choice of interpolation method needs to satisfy continuity for both these quantities. Trilinear interpolation (e.g. our baseline of Teh~\etal~\cite{teh2022adjoint} + time)  has discontinuous
gradients, while quadratic B-splines have continuous gradients but
discontinuous Hessians. Cubic B-splines are the lowest-degree B-splines
that keep both continuous, as you can see in \cref{fig:supp_ladder}.
Our experiments for the BOS tomography support this choice: even when lower-degree
interpolations fit the training measurements similarly well, cubic
B-splines give better predictions in held-out camera views.

\begin{table}[t]
  \caption{\textbf{Smoothness of the three interpolations} along one lattice axis.}
  \centering
  \footnotesize
  \setlength{\tabcolsep}{3pt}
  \begin{tabular*}{\columnwidth}{@{\extracolsep{\fill}}lccc@{}}
    \toprule
    & trilinear & quadratic & cubic \\
    \midrule
    continuity of $\eta$ & $C^0$ & $C^1$ & $C^2$ \\
    nodes per axis & 2 & 3 & 4 \\
    gradient & steps & continuous & continuous \\
    second derivative & zero in cells & steps & continuous \\
    \bottomrule
  \end{tabular*}
  \label{tab:supp_basis}
\end{table}
\section{Derivation of the discrete adjoint}
\label{sec:supp_adjoint}

In this section, we derive the backward updates of \cref{eq:adjoint} and the parameter gradient of \cref{eq:splat} in the main paper, and state how
the ray tracer handles the boundary of the volume and the terminal loss~\cref{sec:losses}. A ray is traced at a fixed frame time $t$, which
we omit, and $\mathbf{g}=\eta\nabla_{\mathbf{x}}\eta$ denotes the right-hand side of
\cref{eq:hamiltons_ray_equation}.

\paragraph{Backward updates.}
One step of the integrator,
\begin{equation}
\begin{aligned}
  \mathbf{v}_{k+1}
  &= \mathbf{v}_k
     + \Delta\sigma\, \eta(\mathbf{x}_k,t)
       \nabla_{\mathbf{x}}\eta(\mathbf{x}_k,t), \\
  \mathbf{x}_{k+1}
  &= \mathbf{x}_k
     + \Delta\sigma\,\mathbf{v}_{k+1},
\end{aligned}
\label{eq:integrator_supp}
\end{equation}
maps $(\mathbf{x}_k,\mathbf{v}_k)$ to
$\mathbf{v}_{k+1}=\mathbf{v}_k+\Delta\sigma\,\mathbf{g}(\mathbf{x}_k)$ and
$\mathbf{x}_{k+1}=\mathbf{x}_k+\Delta\sigma\,\mathbf{v}_{k+1}$, with Jacobian
\begin{equation}
\mathbf{J}_k
=\frac{\partial(\mathbf{x}_{k+1},\mathbf{v}_{k+1})}{\partial(\mathbf{x}_k,\mathbf{v}_k)}
=\begin{bmatrix}
\mathbf{I}+\Delta\sigma^2\mathbf{H}_k & \Delta\sigma\,\mathbf{I}\\
\Delta\sigma\,\mathbf{H}_k & \mathbf{I}
\end{bmatrix},
\label{eq:supp_jacobian}
\end{equation}
where $\mathbf{H}_k=\partial\mathbf{g}/\partial\mathbf{x}$ at $\mathbf{x}_k$ is the symmetric matrix of
\cref{eq:hessian}. The chain rule carries the adjoints one step back through its transpose,
\begin{equation}
\begin{bmatrix}\boldsymbol{\lambda}_k\\ \boldsymbol{\mu}_k\end{bmatrix}
=\mathbf{J}_k^{\top}
\begin{bmatrix}\boldsymbol{\lambda}_{k+1}\\ \boldsymbol{\mu}_{k+1}\end{bmatrix}.
\label{eq:supp_transpose}
\end{equation}
Written out, this is
\begin{equation}
\begin{aligned}
\boldsymbol{\mu}_k &= \boldsymbol{\mu}_{k+1}+\Delta\sigma\,\boldsymbol{\lambda}_{k+1},\\
\boldsymbol{\lambda}_k &= \boldsymbol{\lambda}_{k+1}+\Delta\sigma\,\mathbf{H}_k
  \bigl(\boldsymbol{\mu}_{k+1}+\Delta\sigma\,\boldsymbol{\lambda}_{k+1}\bigr)\\
 &= \boldsymbol{\lambda}_{k+1}+\Delta\sigma\,\mathbf{H}_k\boldsymbol{\mu}_k,
\end{aligned}
\label{eq:supp_backward}
\end{equation}
which is \cref{eq:adjoint}. These updates are the exact transpose of the forward steps, so the gradient is exact for
the discrete integrator at any step size, whereas a continuous adjoint that is discretized
separately~\cite{chen2018neural,bemana2022eikonal} is exact only as $\Delta\sigma\to0$.

\paragraph{Parameter gradient.}
A coefficient $c$ enters step $k$ only through $\mathbf{g}(\mathbf{x}_k)$, with
$\partial\mathbf{v}_{k+1}/\partial c=\Delta\sigma\,\partial\mathbf{g}(\mathbf{x}_k)/\partial c$ and
$\partial\mathbf{x}_{k+1}/\partial c=\Delta\sigma\,\partial\mathbf{v}_{k+1}/\partial c$ by \cref{eq:integrator}.
Summing the contributions of all steps,
\begin{equation}
\begin{aligned}
\frac{\partial\mathcal{L}_r}{\partial c}
&=\sum_{k=0}^{N-1}\Big(\boldsymbol{\lambda}_{k+1}^{\top}\frac{\partial\mathbf{x}_{k+1}}{\partial c}
  +\boldsymbol{\mu}_{k+1}^{\top}\frac{\partial\mathbf{v}_{k+1}}{\partial c}\Big)\\
&=\sum_{k=0}^{N-1}\Delta\sigma\,\boldsymbol{\mu}_k^{\top}\frac{\partial\mathbf{g}(\mathbf{x}_k)}{\partial c},
\end{aligned}
\label{eq:supp_param}
\end{equation}
since $\boldsymbol{\mu}_{k+1}+\Delta\sigma\,\boldsymbol{\lambda}_{k+1}=\boldsymbol{\mu}_k$. For $c=c_{im}$ we have
$\partial\eta/\partial c_{im}=\beta_{im}$, hence
$\partial\mathbf{g}/\partial c_{im}=\eta\nabla_{\mathbf{x}}\beta_{im}+\beta_{im}\nabla_{\mathbf{x}}\eta$, which gives
\cref{eq:splat}. The backward pass already holds $\boldsymbol{\mu}_k$ at step $k$, so the gradient is accumulated in
the same sweep.

\paragraph{Splat onto the coefficients.}
The basis of node $i$ is a product of one-dimensional cubic B-spline weights,
$B_i(\mathbf{x})=w_a(s_x)\,w_b(s_y)\,w_c(s_z)$, where $s_x,s_y,s_z$ are the offsets of $\mathbf{x}$ within its
lattice cell in units of the node spacings $h_x,h_y,h_z$, and $(a,b,c)$ is the position of node $i$ relative to that
cell. Primes denote derivatives with respect to these offsets. Only the $4^3$ nodes around $\mathbf{x}_k$ have nonzero
weight, and sample $k$ adds to each of them its term of \cref{eq:supp_param}, in the frame $m$ of the ray,
\begin{equation}
\begin{aligned}
\Delta\sigma\,\boldsymbol{\mu}_k^{\top}\frac{\partial\mathbf{g}(\mathbf{x}_k)}{\partial c_{im}}
={}&\Delta\sigma\,\phi_m(t)\Big[\big(\boldsymbol{\mu}_k^{\top}\nabla_{\mathbf{x}}\eta_k\big)\,w_aw_bw_c\\
&+\eta_k\Big(\frac{\mu_{k,x}}{h_x}\,w_a'w_bw_c+\frac{\mu_{k,y}}{h_y}\,w_aw_b'w_c\\
&+\frac{\mu_{k,z}}{h_z}\,w_aw_bw_c'\Big)\Big].
\end{aligned}
\label{eq:supp_splat}
\end{equation}
The forward lookup of $\eta_k$ and $\nabla_{\mathbf{x}}\eta_k$ uses the same weights and nodes, so the splat is its
transpose; it is accumulated into the coefficient lattice with atomic additions.

\paragraph{Retracing.}
The backward pass stores no ray states. \cref{eq:integrator} is explicit in reverse,
$\mathbf{x}_k=\mathbf{x}_{k+1}-\Delta\sigma\,\mathbf{v}_{k+1}$ and then
$\mathbf{v}_k=\mathbf{v}_{k+1}-\Delta\sigma\,\mathbf{g}(\mathbf{x}_k)$, so a backward step costs one field
evaluation, with its Hessian, and one splat. We keep the ray state in double precision and evaluate the field in
single precision, and the retraced path then matches the forward path to rounding.

\paragraph{Boundaries and time.}
Outside $V$ the field is the constant $\eta_0$ and rays are straight. Rays start outside $V$; the forward pass counts
the steps $N$ each ray takes inside $V$ and stops at the first step that leaves it, and the backward pass reverses
exactly $N$ steps. Reversing until the ray is outside again would take one step too many or too few for a ray that
starts on a face or within rounding of one, which adds spurious gradient to the outermost coefficients. A ray that
misses $V$ has $N=0$ and zero gradient.
In a cell at the edge of the lattice, nodes beyond the lattice take the value of the nearest edge node, in the lookup
and in the splat alike, so the field stays $C^2$ up to the faces of $V$. Time enters only through $\phi_m(t)$: the
rays of our experiments are traced at frame times, so each reads and updates a single frame, and no temporal
derivative is needed.

\section{Losses}
\label{sec:losses}
The tracer returns the exit state $(\mathbf{x}_N,\mathbf{v}_N)$ of each ray, its state after the first step that
leaves $V$, and receives $\boldsymbol{\lambda}_N=\partial\mathcal{L}_r/\partial\mathbf{x}_N$ and
$\boldsymbol{\mu}_N=\partial\mathcal{L}_r/\partial\mathbf{v}_N$ from automatic differentiation of the loss. The three
applications differ in what they do with the exit ray.

\subsection{BOS tomography.} Outside $V$ the ray is straight, so it meets the background plane of its camera, through
$\mathbf{p}$ with unit normal $\mathbf{n}$, at
\begin{equation}
\mathbf{u}=\mathbf{x}_N+\tau\,\mathbf{v}_N,\qquad
\tau=\frac{(\mathbf{p}-\mathbf{x}_N)\cdot\mathbf{n}}{\mathbf{v}_N\cdot\mathbf{n}}.
\label{eq:supp_hit}
\end{equation}
Let $\mathbf{u}^0$ be the point where the same pixel's ray meets the plane without the medium, and $\mathbf{d}_r$ the
displacement of the background at that pixel, measured by optical flow against the reference frame and expressed on
the plane. The loss of the ray is
\begin{equation}
\mathcal{L}_r=\rho_\delta\big(\mathbf{u}-\mathbf{u}^0-\mathbf{d}_r\big),
\label{eq:supp_loss_bos}
\end{equation}
where $\rho_\delta$ is the Huber function, quadratic below $\delta$ and linear above it, applied to the in-plane
components, with $\delta$ about one pixel. \cref{eq:supp_hit} gives
$\boldsymbol{\lambda}_N=\mathbf{P}^{\top}\nabla_{\mathbf{u}}\mathcal{L}_r$ and
$\boldsymbol{\mu}_N=\tau\,\boldsymbol{\lambda}_N$, with
$\mathbf{P}=\mathbf{I}-\mathbf{v}_N\mathbf{n}^{\top}/(\mathbf{v}_N\cdot\mathbf{n})$: the factor $\tau$ is the lever arm
of BOS, and the farther the background, the more the exit direction weighs against the exit position.

\subsection{Shape through a moving water surface.} 
\paragraph{Our setup.}Here $V$ is a slab around the still water surface. A camera ray enters
it from the air and leaves it into the still water below, and its exit state $(\mathbf{x}_N,\mathbf{v}_N)$ is the
origin and direction of a NeuS ray, along which NeuS renders a color $\mathbf{C}$ and an opacity $\alpha$. A ray that
passes the object reaches the tank floor, refracts through the glass by Snell's law, and meets the displayed pattern,
whose color there is $\mathbf{B}$. With a learned color gain $\mathbf{g}$ per camera, the predicted color of the pixel
is $\hat{\mathbf{I}}_r=\mathbf{g}\odot\mathbf{C}+(1-\alpha)\,\mathbf{B}$, and the loss is
\begin{equation}
\mathcal{L}_r=\big\|\hat{\mathbf{I}}_r-\mathbf{I}_r\big\|_1
+\lambda_o\,\mathrm{BCE}(\alpha,o_r)
+\lambda_s\,\big(\|\nabla s\|-1\big)^2,
\label{eq:supp_loss_water}
\end{equation}
where $\mathbf{I}_r$ is the captured color, $o_r$ the object mask, $\mathrm{BCE}$ the binary cross-entropy, and the
last term the unit-gradient regularizer of the NeuS signed distance $s$, averaged over the samples of the ray;
$\lambda_o=\lambda_s=0.1$. Since $\mathbf{B}$ is known, every pixel beside the object is a BOS measurement of the
waves. The water is further held between the indices of air and water and to a zero mean change over the sequence.
In the second stage, NeuS is refit with the same loss through the recovered, frozen water.

\paragraph{Single-view in the wild.}In the example of Xiong~\etal~\cite{xiong2021inthewild}, a single
camera sees the scene, and optical flow to a reference frame tells where each scene point appears in every frame. The
unknowns are one scene point $\mathbf{P}_q$ per reference pixel $q$ and the water surface, which our generator outputs
as a height; it enters the tracer as a slab whose index steps from air to water at that height. The ray $r$ that images
point $q$ in a frame leaves the slab at $(\mathbf{x}_N,\mathbf{v}_N)$ and is straight below it, and its loss is the
squared distance of the point to that line,
\begin{equation}
\mathcal{L}_r=\big\|\big(\mathbf{I}-\hat{\mathbf{v}}_N\hat{\mathbf{v}}_N^{\top}\big)\big(\mathbf{P}_q-\mathbf{x}_N\big)\big\|^2 .
\label{eq:supp_loss_wild}
\end{equation}
The regularizers are theirs: the curvature of the surface, its residual in the wave equation, and the total variation
of the depth map of the points.

\subsection{Dynamic GRIN optimization}
\paragraph{Caustic display.}
For each view, rays start on a planar source and reach the receiving
plane at points $\mathbf{u}_r$, computed by \cref{eq:supp_hit}.
Their contributions form an image of $B=256\times256$ bins,
\begin{equation}
S_b=\sum_r
\big|\mathbf{v}_{N,r}\cdot\mathbf{n}\big|\,
\kappa_b(\mathbf{u}_r),
\label{eq:supp_image}
\end{equation}
where $\mathbf{n}$ is the plane's unit normal and $\kappa_b$ is a
normalized radial tent kernel that distributes each hit over its
neighboring $4\times4$ bins. Each contribution is weighted by the
magnitude of the exit vector's normal component.

Let $\hat{J}$ and $J$ be the rendered and target images, respectively,
both normalized to unit mean. We minimize their mean squared error,
\begin{equation}
\mathcal{L}=\frac{1}{B}\sum_{b=1}^{B}
\big(\hat{J}_b-J_b\big)^2,
\label{eq:supp_loss_display}
\end{equation}
averaged over both views and the frames in each batch.
As in Teh~\etal~\cite{teh2022adjoint}, this loss is evaluated on the
accumulated image. For the adjoint calculation, we define the local
per-ray loss
\begin{equation}
\mathcal{L}_r=\sum_{b=1}^{B}w_b\,
\big|\mathbf{v}_{N,r}\cdot\mathbf{n}\big|\,
\kappa_b(\mathbf{u}_r),
\qquad
w_b=\frac{\partial\mathcal{L}}{\partial S_b}.
\label{eq:supp_loss_display_ray}
\end{equation}
The weights $w_b$ measure how each bin affects the image loss,
including its normalization. They are evaluated at the current image
and held fixed when differentiating $\mathcal{L}_r$. This gives the
same derivatives with respect to ray $r$'s exit state as the image
loss, providing the terminal gradients
$(\boldsymbol{\lambda}_{N,r},\boldsymbol{\mu}_{N,r})$
for the adjoint tracer.

\paragraph{Dynamic lens.}For the growing dynamic lens, the
measurements are the exit rays themselves: with $\hat{\mathbf{v}}_N$ the unit exit direction and $\mathbf{u}$ the hit
on a plane behind the lens, 
\begin{equation}
\mathcal{L}_r=\rho_\delta(\mathbf{u}-\mathbf{u}^\star)+\rho_\delta(\hat{\mathbf{v}}_N-\hat{\mathbf{v}}^\star)
\label{eq:supp_loss_lens}
\end{equation}
against the exit rays $(\mathbf{u}^\star,\hat{\mathbf{v}}^\star)$ of the true lens.
\section{Accelerating lattice generation and ray tracing}
\label{sec:supp_acceleration}

In this section, we describe further details of our hardware acceleration to improve the speed of the method. In particular we focus on the lattice generation and ray tracing and how it maps efficiently onto a GPU. 

Every training step regenerates $N_xN_yN_zK$ spline coefficients. Nodes that
share two coordinates can reuse a plane sample, and nodes that share one
coordinate can reuse its contribution to the first MLP layer. On an RTX~4090,
our fused generator evaluates all 7.3 million coefficients of a $97^3\times8$
lattice and backpropagates through them in 85\,ms. The same network takes
1.01\,s in PyTorch with gradient checkpointing.\footnote{The 70\,ms and
664\,ms timings in \cref{sec:acceleration} use a smaller generator
($R=40$, $F=20$, $L_f=3$).}

\paragraph{Reuse across lattice nodes.}
All nodes at $(i,j)$ use the same $xy$-plane sample $P_{xy}[i,j]$ across
depths and frames. We bilinearly sample each of the six planes once per
distinct index pair and gather the cached rows in \cref{eq:plane_features}.
On the $97^3\times8$
lattice, this reduces 43.8 million bilinear samples to
$3(97^2)+3(97)(8)=30{,}555$ samples (\cref{tab:reuse_cost}).

\begin{figure*}[t]
  \centering
  \includegraphics[width=\textwidth]{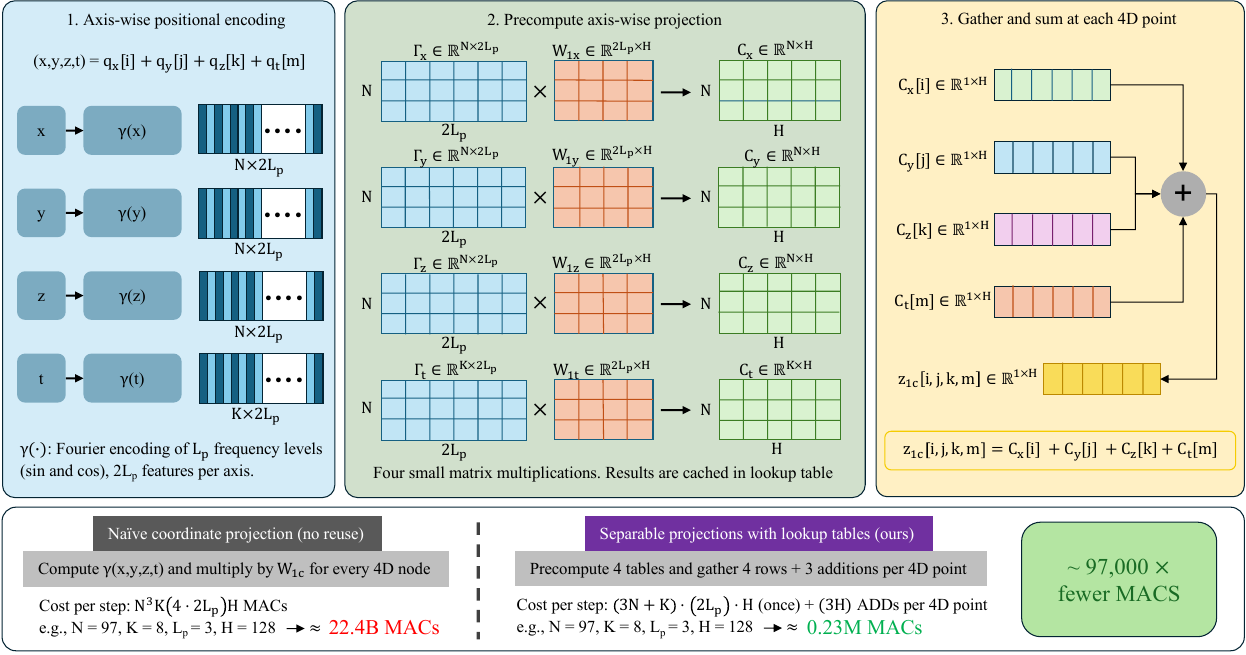}
  \caption{\textbf{Separable coordinate projection.} Four tables with
  $3N+K$ rows in total supply the coordinate term at all $N^3K$ nodes.
  The multiply--accumulate counts apply to this term of the first layer.}
  \label{fig:supp_posenc}
\end{figure*}

The coordinate Fourier encoding concatenates one encoding per axis. We project
each distinct coordinate $q_a[u]$ once and store
$C_a[u]=W_{1a}^{\top}\gamma(q_a[u])$ for $a\in\{x,y,z,t\}$
(\cref{fig:supp_posenc}). The first-layer preactivation at node $(i,j,k,m)$ is
\begin{equation}
\begin{aligned}
  \mathbf{z}_1 ={}& W_{1f}^{\top}\gamma_f(\mathbf{f})+\mathbf{b}_1 \\
                  &+ C_x[i]+C_y[j]+C_z[k]+C_t[m].
\end{aligned}
\label{eq:supp_gather}
\end{equation}
In the kernel, we fold $\mathbf{b}_1$ into $C_x$.

\paragraph{Fused evaluation.}
One Triton~\cite{tillet2019triton} program processes $B_x=64/K$ consecutive
$x$ positions at fixed $(j,k)$ across the $K$ frames. These 64 nodes need
$1+2B_x+2K+B_xK$ distinct plane-table rows instead of $6B_xK$, whatever the
lattice size: 97 rows instead of 384 for $K=8$. The kernel projects the plane products in FP32, Fourier-encodes the
result, and evaluates the MLP with FP16 operands and FP32 accumulation.
For the backward pass, we save only the features $\mathbf{f}$ of
\cref{eq:plane_features} and the preactivations $\mathbf{z}_1$ of
\cref{eq:supp_gather} per node, the latter in FP16. Four backward kernels recompute the remaining activations,
accumulate weight gradients across tiles, and sum contributions to shared
table rows within each tile before writing the gradients to global memory.

\begin{figure*}[t]
  \centering
  \includegraphics[width=\textwidth]{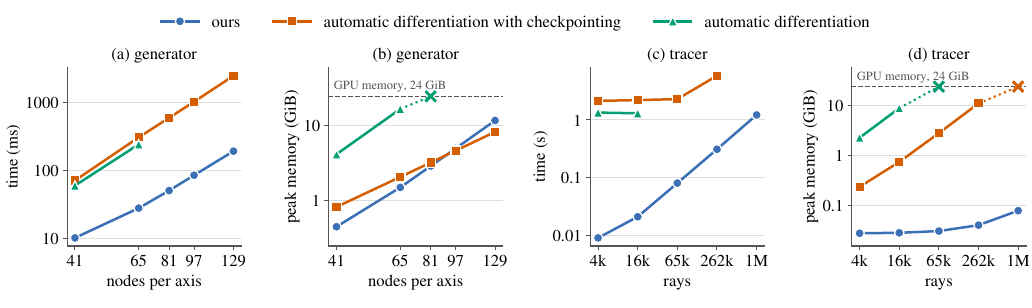}
  \caption{\textbf{Forward and backward time and peak GPU memory} on a
  24\,GiB RTX~4090. (a,b) Generator on $N^3\times8$ lattices with $R=64$,
  $F=32$, $(L_p,L_f)=(3,5)$, and three hidden layers of width 128 (median of
  seven passes). (c,d) Tracer on a $97^3\times8$ lattice (median of three
  passes). PyTorch baselines use automatic differentiation with or without
  checkpointing. We checkpoint the generator in slabs eight nodes thick and
  the tracer every 16 integration steps. Crosses mark the first size to
  exceed GPU memory.}
  \label{fig:supp_speed}
\end{figure*}

\paragraph{Time and memory.}
Across the tested lattice sizes, the fused generator is $7$--$13\times$ faster
than checkpointed PyTorch (\cref{fig:supp_speed}a,b). From $N=97$ onward it
uses more memory, reaching 4.9\,GiB at $N=97$ and 11.5\,GiB at $N=129$.
At $N=161$, the same per-node storage costs about 22\,GiB for the generator alone. Relative errors against PyTorch are below $6\times10^{-4}$ for the spline coefficients $c_{im}$ and $8\times10^{-4}$ for the gradients with respect to the planes, the projections, and the MLP weights.

The CUDA tracer assigns one thread per ray and retraces the path during the
backward pass (\cref{sec:supp_adjoint}), so per-ray memory is independent of
the number of integration steps. With the same field, integrator, step size,
and precision, exit positions agree with PyTorch to $2\times10^{-4}$\,mm on
a 300\,mm volume and gradients to $10^{-5}$ relative error. Plain automatic
differentiation exhausts GPU memory at the 65{,}536-ray batch used for
hot-water BOS. Over the batch sizes where checkpointed PyTorch fits, the
adjoint is $19$--$233\times$ faster. A forward and backward pass for one million rays
takes 1.2\,s and uses under 0.1\,GiB (\cref{fig:supp_speed}c,d). 

Both the Triton kernels and the CUDA tracer are wrapped as PyTorch autograd functions, so training uses a standard PyTorch optimizer.
\section{Data Processing}
\label{sec:supp_data}

This section describes how the captures of \cref{sec:hardware} are calibrated and turned into the measurements that the methods are fitted to.

\begin{figure*}[t]
  \centering
  \includegraphics[width=\textwidth]{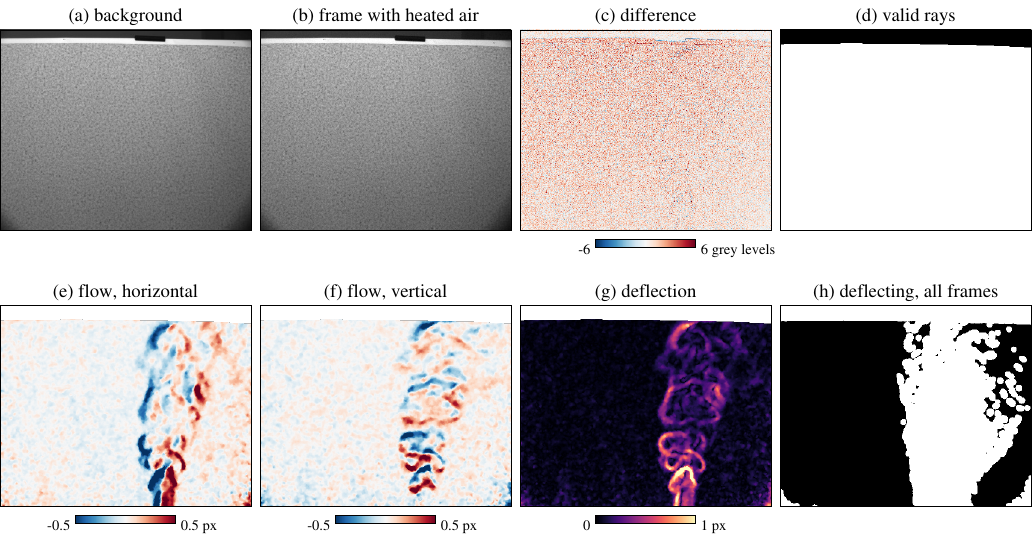}
  \caption{\textbf{BOS measurement for one camera.} (a) Background, the mean of 61 frames. (b) A frame with heated air. (c) Their difference. (d) Pixels that become valid rays. (e, f) Optical flow from the frame to the background. (g) Deflection magnitude. (h) Pixels that deflect in some frame, dilated.}
  \label{fig:supp_bos_processing}
\end{figure*}

\subsection{Background-oriented schlieren}
\label{sec:supp_data_bos}

\paragraph{Calibration.}
We calibrate the cameras jointly by moving a ChArUco board through their shared field of view. To estimate the pose of each background panel, we average the background frames from the corresponding camera, match SIFT features in the average image to the print file, refine the match densely, and fit the panel plane. We calibrate the panels on the tank walls with the tank empty.

\paragraph{Deflections.}
\cref{fig:supp_bos_processing} shows the processing steps for one camera in the heated-air rig. We form the background by averaging frames recorded without the medium. The rig can shift slightly between recordings, so we align the background to the capture using phase correlation. For each frame, we match the mean brightness of the two images and use DIS~\cite{kroeger2016fast} to estimate dense optical flow from the frame to the background. The heated air shifts the pattern by a fraction of a pixel. The plume is barely visible in the difference image (\cref{fig:supp_bos_processing}c) and is resolved by the flow (\cref{fig:supp_bos_processing}e--g).

We keep pixels where the forward and backward flows agree and where both images have usable intensities. We then subtract the median flow in each frame to remove any residual image-wide shift. Of the remaining pixels, we take every other one whose ray crosses the reconstruction volume and hits the printed pattern (\cref{fig:supp_bos_processing}d). The flow gives the displacement of that intersection, $\mathbf{d}_r$ in \cref{eq:supp_loss_bos}.

For the hot-water capture, we record the background through still water. The flow measures deflection relative to that reference, and we reconstruct the change in refractive index relative to still water. We trace straight camera rays up to the reconstruction volume and omit refraction at the flat tank walls.

\paragraph{Ambient nodes.}
For each camera, we mark pixels whose flow exceeds a threshold in at least one frame, then dilate the resulting mask (\cref{fig:supp_bos_processing}h). We label a lattice node as ambient if it is visible in all cameras and projects outside every dilated mask. For our method and both grid baselines, a prior anchors the refractive index at these nodes to that of the surrounding medium.

\subsection{Shape through a moving water surface}
\label{sec:supp_data_water}

\paragraph{Calibration.}
We calibrate the three cameras in the dry tank using printed ChArUco boards and account for refraction through the glass floor in the fit. We record the board flat on the floor and again at a raised position to resolve the ambiguity of a single plane. We include a ChArUco pattern shown on the display in the same fit to locate its pixel plane below the tank floor. We register the displayed wavelet pattern using photographs taken through still water. To estimate the still-water level, we use separate calibration images of the display taken through still water with the object removed.

\paragraph{Frames.}
We select a contiguous segment of the wave sequence with strong surface motion and mask the object by color in each frame. For each camera, we also photograph the display through still water with the screen set to black and to white. We reserve the still-water object sequence for evaluation.
\section{Ablation Experiments}
\label{sec:supp_ablations}
The ablations are run mainly on the heated-air capture for BOS tomography (\cref{sec:bost}) and scored on camera views that are not used for training. Besides the camera held out in the main paper (\cref{fig:bos_real}), we hold out a second and then a third camera view. With three views held out, the held-out and the training cameras alternate along the arc, and the training cameras are 63$^\circ$ and 71$^\circ$ apart. \cref{tab:supp_air} gives the residuals on the held-out views for every method of this section, and \cref{fig:supp_air_one,fig:supp_air_two,fig:supp_air_three} show, with one, two, and three cameras held out, each method's predicted deflection and its reconstructed field. Ours with cubic interpolation is the method of the main paper. We also use the hot-water capture to show the effect of the interpolation on the predicted deflection (\cref{fig:supp_water_interpolation}), and the simulated flame and the growing Luneburg lens, where the true field is known, to compare against ground truth (\cref{tab:supp_flame,tab:supp_lens}).

\begin{table*}[t]
  \caption{\textbf{Heated air: all methods.} Residual on the deflecting rays of the held-out views (px) over all 91 frames, and training time (min), with 1, 2, and 3 of the six cameras held out. Teh~\etal\ + time is a directly optimized trilinear grid and the B-spline grid its cubic B-spline counterpart. He~\etal\ and Lu~\etal\ are run with their released code; Lu~\etal\ fit one field per frame, and their time is the sum over the 91 frames. Ours is the generator with trilinear, quadratic B-spline, or cubic B-spline interpolation.}
  \centering
  \small
  \begin{tabular*}{\textwidth}{@{\extracolsep{\fill}}lcccccc@{}}
    \toprule
    & \multicolumn{2}{c}{1 camera held out} & \multicolumn{2}{c}{2 cameras held out} & \multicolumn{2}{c}{3 cameras held out} \\
    \cmidrule(lr){2-3}\cmidrule(lr){4-5}\cmidrule(l){6-7}
    method & px & min & px & min & px & min \\
    \midrule
    Teh~\etal~\cite{teh2022adjoint} + time & 0.355 & \textbf{3.4} & 0.380 & \textbf{3.4} & 0.392 & \textbf{3.4} \\
    B-spline grid + time & 0.298 & 4.5 & 0.313 & 4.4 & 0.319 & 4.4 \\
    \midrule
    He~\etal~\cite{he2026tensor} & 0.266 & 39.1 & 0.305 & 39.0 & 0.315 & 38.6 \\
    Lu~\etal~\cite{lu2026neural} & 0.193 & 648 & 0.234 & 659 & 0.233 & 677 \\
    \midrule
    ours (trilinear) & 0.204 & 9.5 & 0.239 & 9.5 & 0.252 & 9.6 \\
    ours (quadratic) & 0.195 & 10.3 & 0.221 & 10.4 & 0.230 & 10.3 \\
    ours (cubic) & \textbf{0.191} & 10.3 & \textbf{0.214} & 10.4 & \textbf{0.220} & 10.3 \\
    \bottomrule
  \end{tabular*}
  \label{tab:supp_air}
\end{table*}

\subsection{Camera Sparsity}
\label{sec:supp_cameras}
\begin{figure*}[t]
  \centering
  \includegraphics[width=\textwidth]{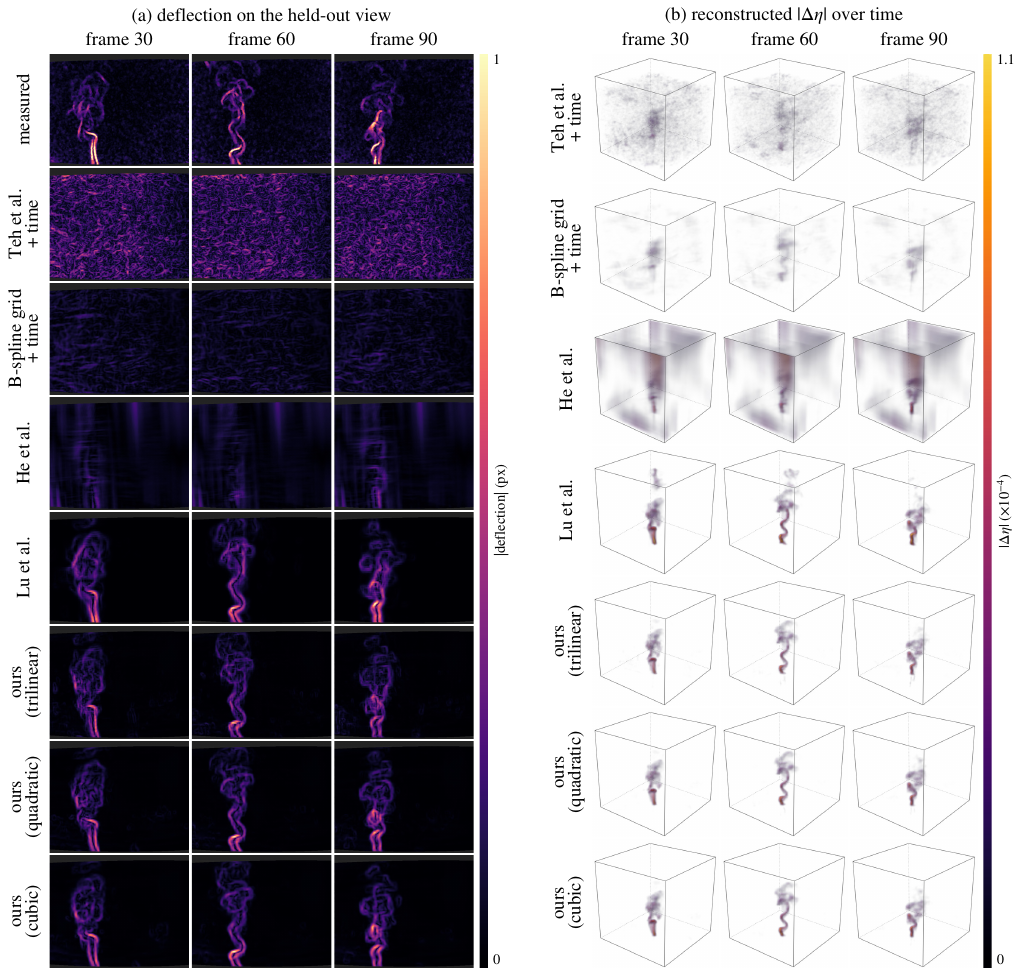}
  \caption{\textbf{Heated air, one camera held out: all methods.} The grid of Teh~\etal~\cite{teh2022adjoint} + time, a directly optimized cubic B-spline grid, He~\etal~\cite{he2026tensor}, Lu~\etal~\cite{lu2026neural}, and our generator with trilinear, quadratic B-spline, and cubic B-spline interpolation, all trained on five cameras. (a) Measured and predicted deflection on the held-out view of \cref{fig:bos_real} in the main paper. (b) The reconstructed $|\Delta \eta|$. The residuals over all frames are in \cref{tab:supp_air}.}
  \label{fig:supp_air_one}
\end{figure*}

\begin{figure*}[t]
  \centering
  \includegraphics[width=\textwidth]{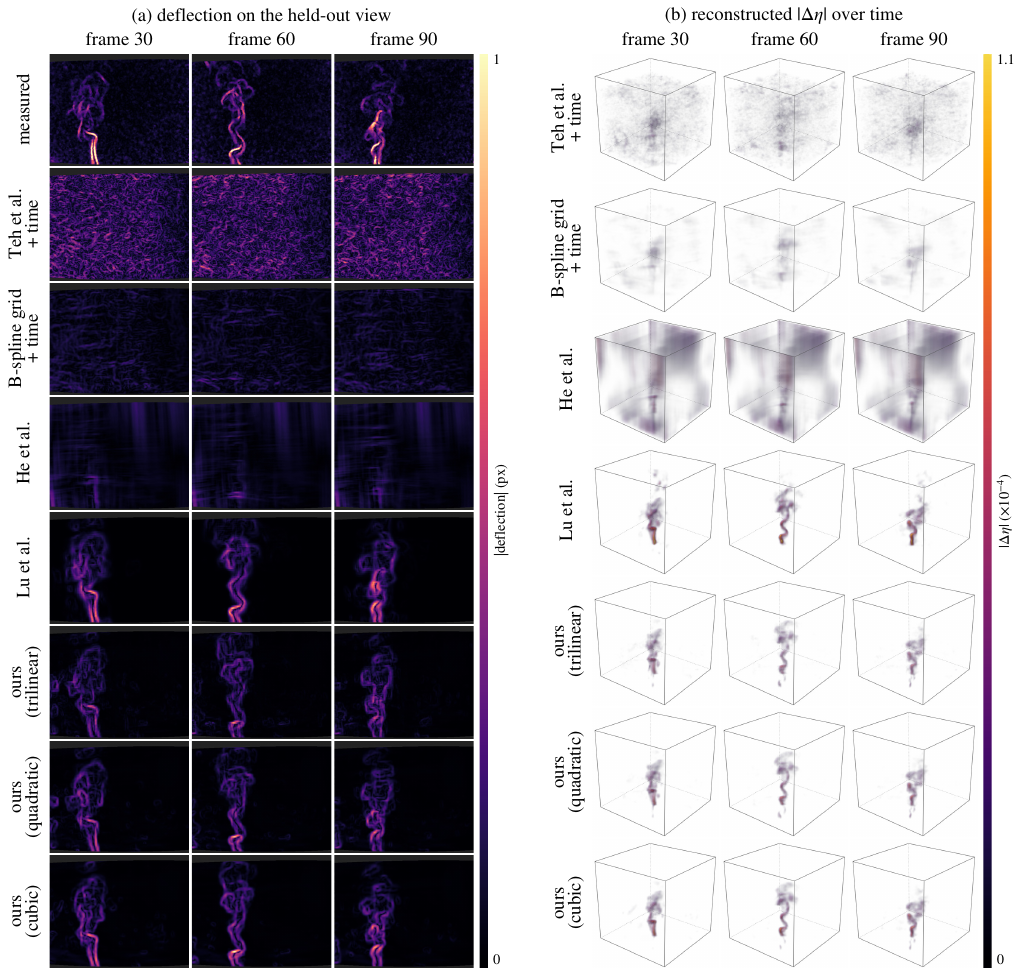}
  \caption{\textbf{Heated air, two cameras held out: all methods.} The grid of Teh~\etal~\cite{teh2022adjoint} + time, a directly optimized cubic B-spline grid, He~\etal~\cite{he2026tensor}, Lu~\etal~\cite{lu2026neural}, and our generator with trilinear, quadratic B-spline, and cubic B-spline interpolation, all trained on four cameras. (a) Measured and predicted deflection on the held-out view of \cref{fig:bos_real} in the main paper. (b) The reconstructed $|\Delta \eta|$. The residuals over all frames are in \cref{tab:supp_air}.}
  \label{fig:supp_air_two}
\end{figure*}

\begin{figure*}[t]
  \centering
  \includegraphics[width=\textwidth]{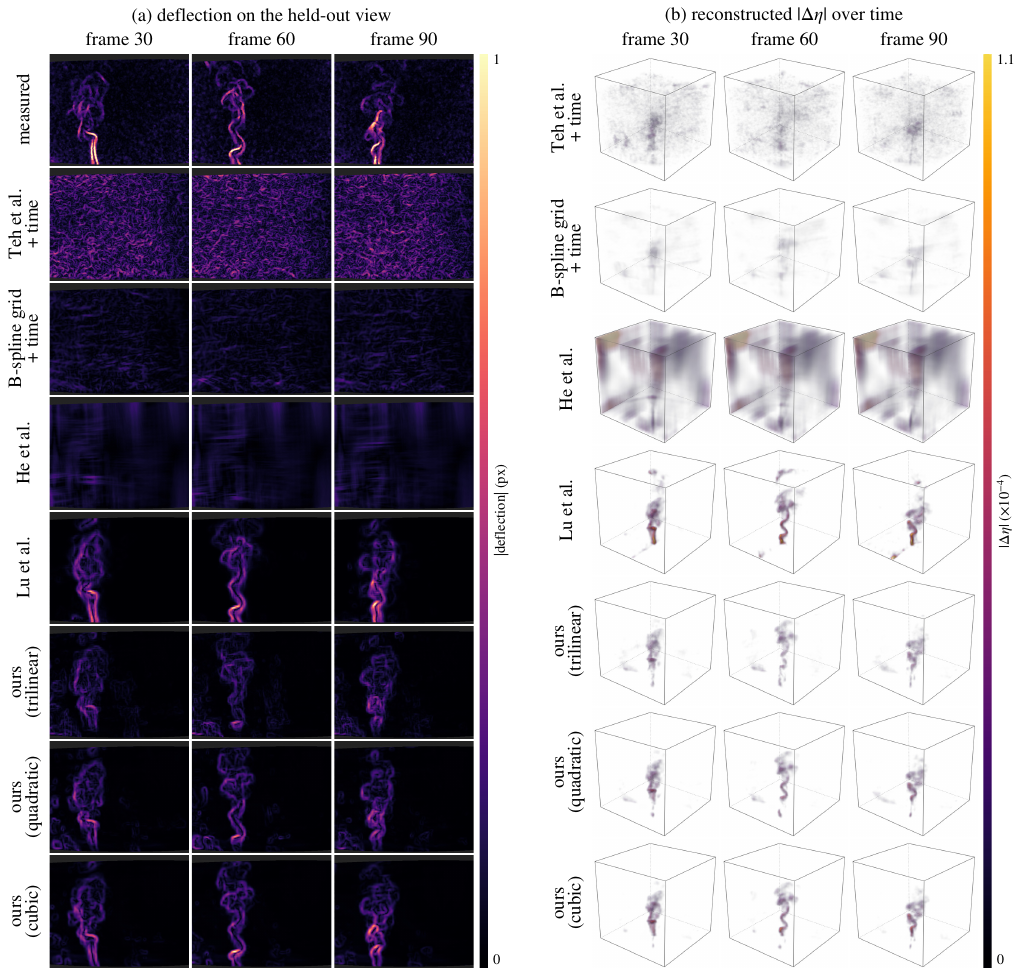}
  \caption{\textbf{Heated air, three cameras held out: all methods.} The grid of Teh~\etal~\cite{teh2022adjoint} + time, a directly optimized cubic B-spline grid, He~\etal~\cite{he2026tensor}, Lu~\etal~\cite{lu2026neural}, and our generator with trilinear, quadratic B-spline, and cubic B-spline interpolation, all trained on three cameras. (a) Measured and predicted deflection on the held-out view of \cref{fig:bos_real} in the main paper. (b) The reconstructed $|\Delta \eta|$. The residuals over all frames are in \cref{tab:supp_air}.}
  \label{fig:supp_air_three}
\end{figure*}

\cref{tab:supp_air} compares all methods as training cameras are removed. Ours has the lowest held-out residual at every number of cameras, and with three training cameras it leaves less than He~\etal~\cite{he2026tensor} with five. The same holds on the simulated flame (\cref{tab:supp_flame}).
Lu~\etal~\cite{lu2026neural} come closest, but take about 11\,h against 10\,min for ours. \cref{fig:supp_air_one,fig:supp_air_two,fig:supp_air_three} show the corresponding predictions and reconstructions.

\subsection{Interpolation Strategy}
\label{sec:supp_interpolation}

\begin{figure*}[t]
  \centering
  \includegraphics[width=\textwidth]{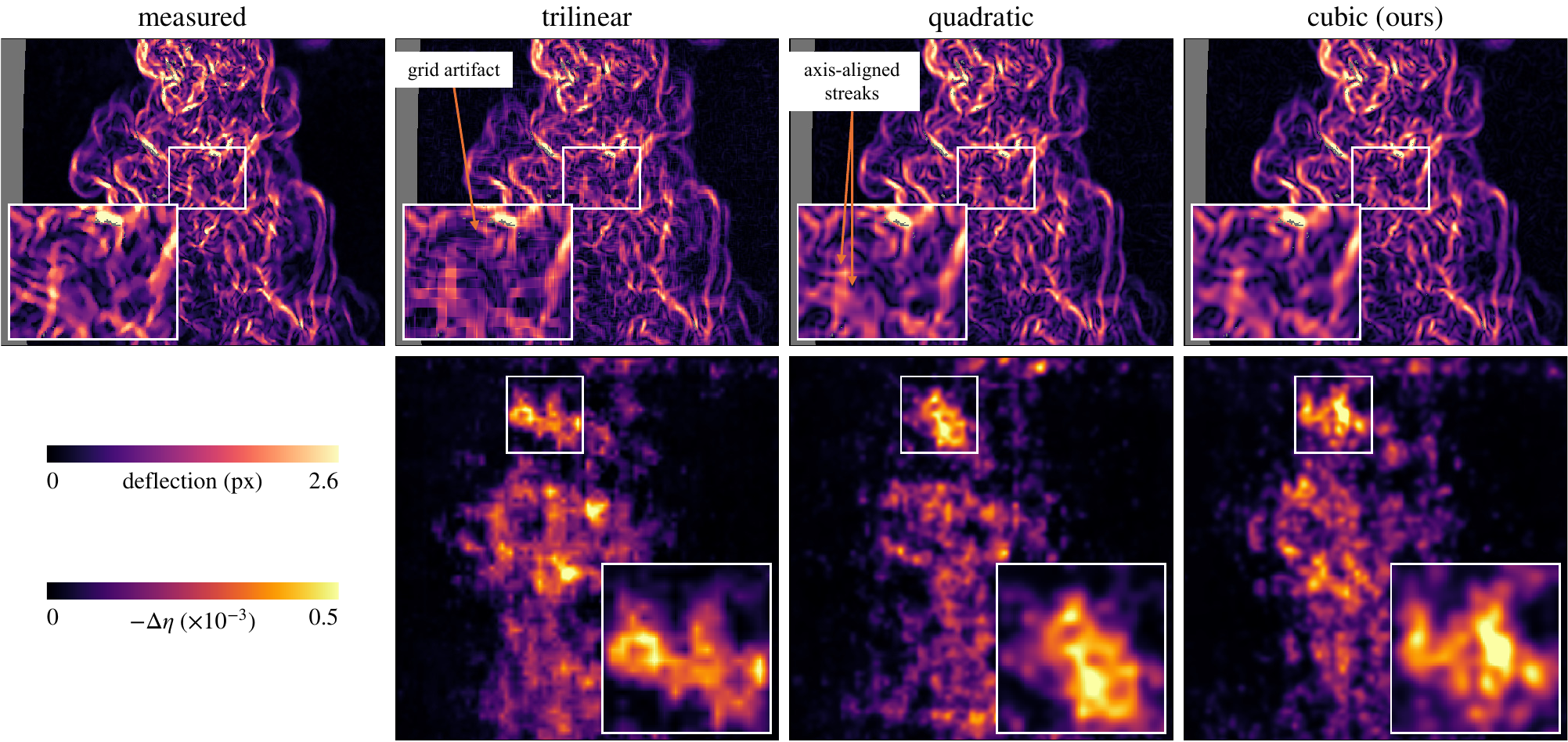}
  \caption{\textbf{Hot water: interpolation.} Top: measured and predicted deflection on one camera. Bottom: a slice of the reconstructed index change. Trilinear interpolation leaves a grid pattern and quadratic faint axis-aligned streaks; cubic leaves neither.}
  \label{fig:supp_water_interpolation}
\end{figure*}

The second ablation considers the choice of interpolation method used in our method. We keep the generator and its training fixed and change only the interpolation of the generated lattice: trilinear, quadratic B-spline, or cubic B-spline (\cref{fig:supp_ladder,tab:supp_basis}). These are the three rows of ours in \cref{tab:supp_air}. Cubic has the lowest held-out residual at every number of cameras, and the gap to the lower orders widens as cameras are removed. On hot water, trilinear interpolation leaves a grid pattern in the predicted deflection and quadratic faint streaks (\cref{fig:supp_water_interpolation}). On the simulated flame, where the true field is known, ours with cubic interpolation has the lowest held-out residual (\cref{tab:supp_flame}).

\subsection{Generator and Interpolation Influence}
\label{sec:supp_generator}
We compare all four combinations of two choices: lattice coefficients optimized directly (a grid) or produced by our generator, and trilinear or cubic B-spline interpolation. In \cref{tab:supp_air}, the two grids are Teh~\etal~\cite{teh2022adjoint} + time and the B-spline grid, which keeps that baseline's training and uses our interpolation, tracer, and adjoint; the two generated lattices are ours (trilinear) and ours (cubic). Both grids fit their training views (0.08 to 0.15\,px, against 0.11 to 0.13\,px with the generator) but not the held-out ones, where the generator lowers the residual by more than 30\% for either interpolation. The same holds in simulation: the error of the B-spline grid is about twice ours on the flame (\cref{tab:supp_flame}) and eight times ours on the Luneburg lens (\cref{tab:supp_lens}). The generalization to unseen views therefore comes mainly from the generator; the cubic B-spline mainly gives the tracer and its adjoint a smooth field with continuous gradients and Hessians (\cref{sec:supp_basis}), and adds a smaller gain in accuracy.

\section{Additional Results}
\label{sec:supp_results}

This section gives the further results that \cref{sec:experiments} of the main paper refers to, in the same order. The supplemental videos show the reconstructions over time.

\subsection{Background-oriented schlieren tomography}
\begin{figure*}[p]
  \centering
  \includegraphics[width=\textwidth]{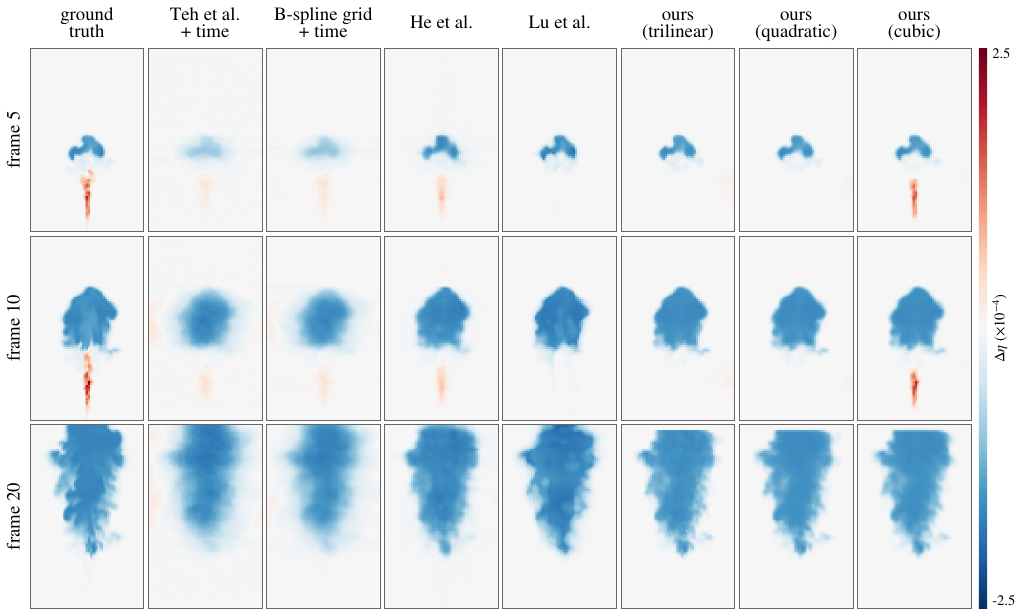}
  \caption{\textbf{Simulated flame, five training cameras, one held out.} A slice of the reconstructed $\Delta\eta$ through the jet axis at three frames, for the ground truth and every method of \cref{tab:supp_flame}.}
  \label{fig:supp_flame}

  \vspace{2em}

  \captionsetup{type=table}
  \caption{\textbf{Simulated flame:} With 1, 2, and 3 of the six cameras held out: relative $\ell_2$ error of the reconstructed $\Delta\eta$ inside the plume, and residual on the deflecting rays of the held-out views (px), over the four scored frames. The methods are those of \cref{tab:supp_air}.}
  \label{tab:supp_flame}
  \small
  \begin{tabular*}{\textwidth}{@{\extracolsep{\fill}}lcccccc@{}}
    \toprule
    & \multicolumn{3}{c}{rel.\ $\ell_2$} & \multicolumn{3}{c}{held-out residual (px)} \\
    \cmidrule(lr){2-4}\cmidrule(l){5-7}
    cameras held out & 1 & 2 & 3 & 1 & 2 & 3 \\
    \midrule
    Teh~\etal~\cite{teh2022adjoint} + time & 0.338 & 0.389 & 0.437 & 0.779 & 0.792 & 0.795 \\
    B-spline grid + time & 0.319 & 0.367 & 0.421 & 0.725 & 0.745 & 0.764 \\
    \midrule
    He~\etal~\cite{he2026tensor} & 0.189 & 0.227 & 0.282 & 0.409 & 0.494 & 0.636 \\
    Lu~\etal~\cite{lu2026neural} & 0.213 & 0.231 & 0.284 & 0.445 & 0.461 & 0.643 \\
    \midrule
    ours (trilinear) & 0.198 & 0.215 & 0.242 & 0.350 & 0.378 & 0.445 \\
    ours (quadratic) & 0.193 & 0.196 & \textbf{0.229} & 0.330 & 0.348 & 0.409 \\
    ours (cubic) & \textbf{0.153} & \textbf{0.184} & 0.230 & \textbf{0.308} & \textbf{0.336} & \textbf{0.408} \\
    \bottomrule
  \end{tabular*}
\end{figure*}

\paragraph{Simulated flame.}
\cref{tab:supp_flame} gives, for every method and with one, two, and three cameras held out, the error of the reconstructed field and the residual on the held-out views, and \cref{fig:supp_flame} shows a slice of the reconstructions with one camera held out. The two grids leave more than 70\% of the deflection on the held-out views unexplained. Ours with cubic interpolation has the lowest held-out residual at every number of cameras.

\begin{figure*}[p]
  \centering
  \includegraphics[height=0.9\textheight]{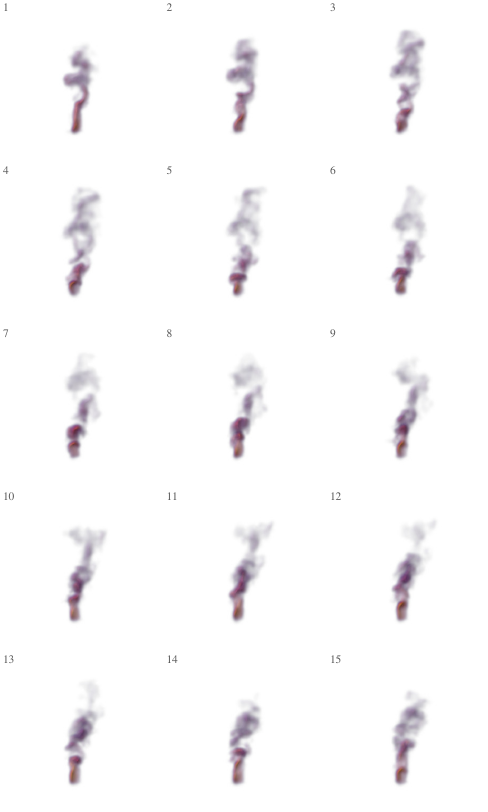}
  \caption{\textbf{Real data, capture 1: heated air, ours.}}
  \label{fig:supp_additional_results_all_air_1}
\end{figure*}

\begin{figure*}[p]
  \centering
  \includegraphics[height=0.9\textheight]{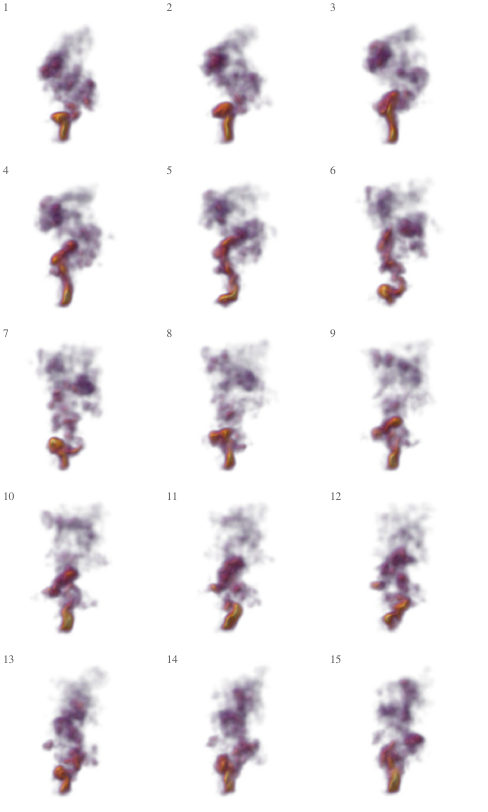}
  \caption{\textbf{Real data, capture 2: heated air, ours.}}
  \label{fig:supp_additional_results_all_air_2}
\end{figure*}

\paragraph{Heated air.}
\cref{fig:supp_additional_results_all_air_1} shows our reconstruction of the capture of the main paper over its first 15 frames (half a second), and \cref{fig:supp_additional_results_all_air_2} shows that of a second capture of the same kind with four cameras, three of which are used for training. See the supplemental videos for the full sequences.

\begin{figure*}[p]
  \centering
  \includegraphics[height=0.9\textheight]{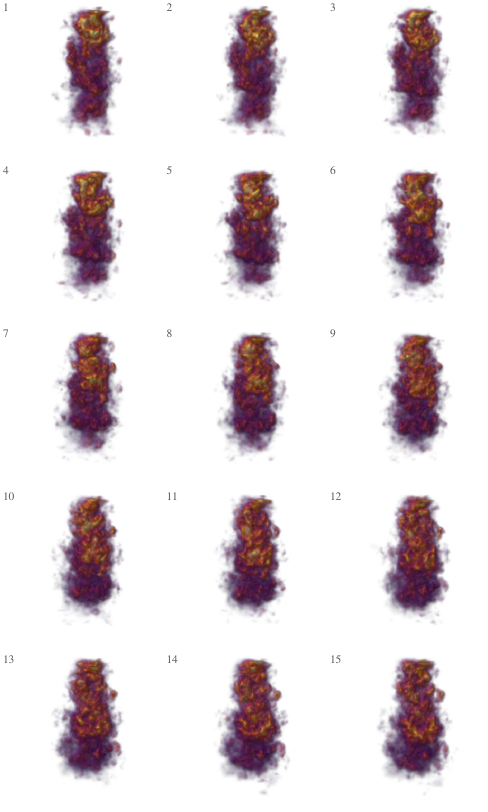}
  \caption{\textbf{Real data, capture 3: hot water mixing, ours.}}
  \label{fig:supp_additional_results_all_water}
\end{figure*}

\paragraph{Hot water.}
\cref{fig:supp_additional_results_all_water} shows our reconstruction of the hot-water capture, drawn in the same way. The reconstructions of the other methods are in the supplemental videos, and the effect of the interpolation on this capture is shown in \cref{fig:supp_water_interpolation}.

\subsection{Shape through a moving water surface}
\begin{figure*}[p]
  \centering
  \begin{minipage}[t]{0.47\textwidth}
    \captionsetup{type=table}
    \caption{\textbf{Simulated shape through water.} Image metrics against the still-water frame and geometry against the true shape.}
    \label{tab:supp_sdf_sim}
    \centering
    \footnotesize
    \setlength{\tabcolsep}{3pt}
    \begin{tabular*}{\linewidth}{@{\extracolsep{\fill}}lccccc@{}}
    \toprule
    & \multicolumn{3}{c}{Image} & \multicolumn{2}{c}{Geometry (mm)} \\
    \cmidrule(lr){2-4} \cmidrule(lr){5-6}
    Method & PSNR$\uparrow$ & SSIM$\uparrow$ & LPIPS$\downarrow$ & Chamfer$\downarrow$ & F@1$\uparrow$ \\
    \midrule
    NeuS~\cite{wang2021neus}       & 21.01 & 0.498 & 0.296 & 1.66 & 0.445 \\
    Median + NeuS                  & 20.81 & 0.465 & 0.271 & 1.38 & 0.476 \\
    NeRFrac~\cite{zhan2023nerfrac} & 20.23 & 0.454 & 0.396 & --   & --    \\
    Ours + NeuS                    & \textbf{28.82} & \textbf{0.856} & \textbf{0.120} & \textbf{0.76} & \textbf{0.738} \\
    \bottomrule
    \end{tabular*}
  \end{minipage}\hfill
  \begin{minipage}[t]{0.49\textwidth}
    \captionsetup{type=table}
    \caption{\textbf{Shape through a moving water surface: accuracy and completeness.} Median distance from the reconstructed surface to the still-water NeuS mesh (accuracy) and from that mesh to the reconstructed surface (completeness), in mm. NeRFrac~\cite{zhan2023nerfrac} is not listed, as in the geometry columns of \cref{tab:sdf_real}. Bold marks the best per object.}
    \label{tab:supp_sdf_geometry}
    \centering
    \footnotesize
    \begin{tabular*}{\linewidth}{@{\extracolsep{\fill}}llcc@{}}
    \toprule
    object & method & accuracy (mm) & completeness (mm) \\
    \midrule
    Castle & NeuS~\cite{wang2021neus} & 1.94 & 2.44 \\
     & Median + NeuS & 2.19 & 1.40 \\
     & Ours + NeuS & \textbf{1.02} & \textbf{1.04} \\
    \midrule
    Octopus & NeuS~\cite{wang2021neus} & 1.00 & \textbf{1.24} \\
     & Median + NeuS & 0.91 & 1.49 \\
     & Ours + NeuS & \textbf{0.83} & 1.49 \\
    \midrule
    Shell & NeuS~\cite{wang2021neus} & 3.44 & 7.59 \\
     & Median + NeuS & 1.24 & 1.42 \\
     & Ours + NeuS & \textbf{1.10} & \textbf{1.14} \\
    \bottomrule
    \end{tabular*}
  \end{minipage}

  \vspace{1.5em}
  \captionsetup{type=figure}
  \includegraphics[width=\textwidth]{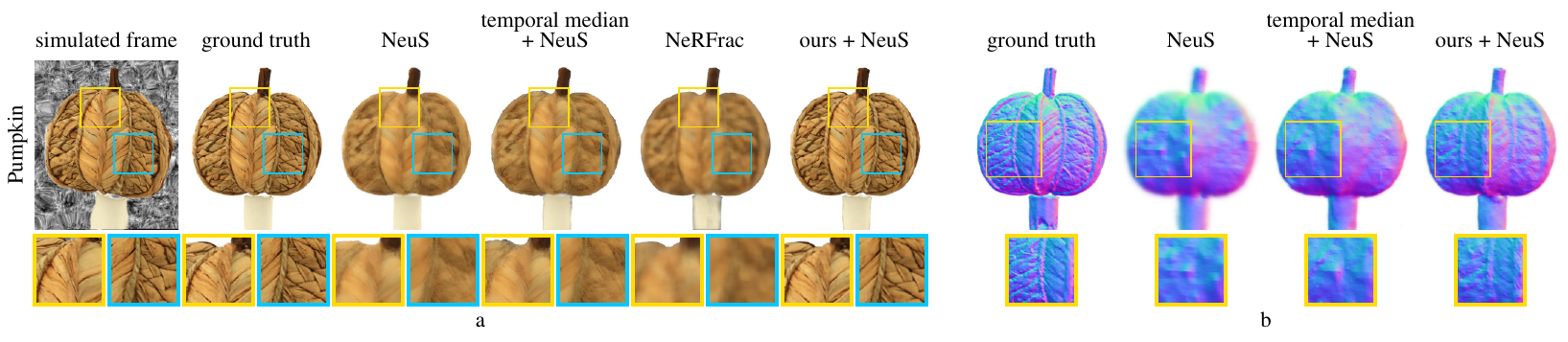}
  \caption{\textbf{Simulated data, shape through water.} (a) A simulated frame, the true object, and each method's rendering, with two zoomed insets. (b) Reconstructed normal maps, with the true object as reference.}
  \label{fig:supp_sdf_sim}

  \vspace{1.5em}
  \includegraphics[width=\textwidth]{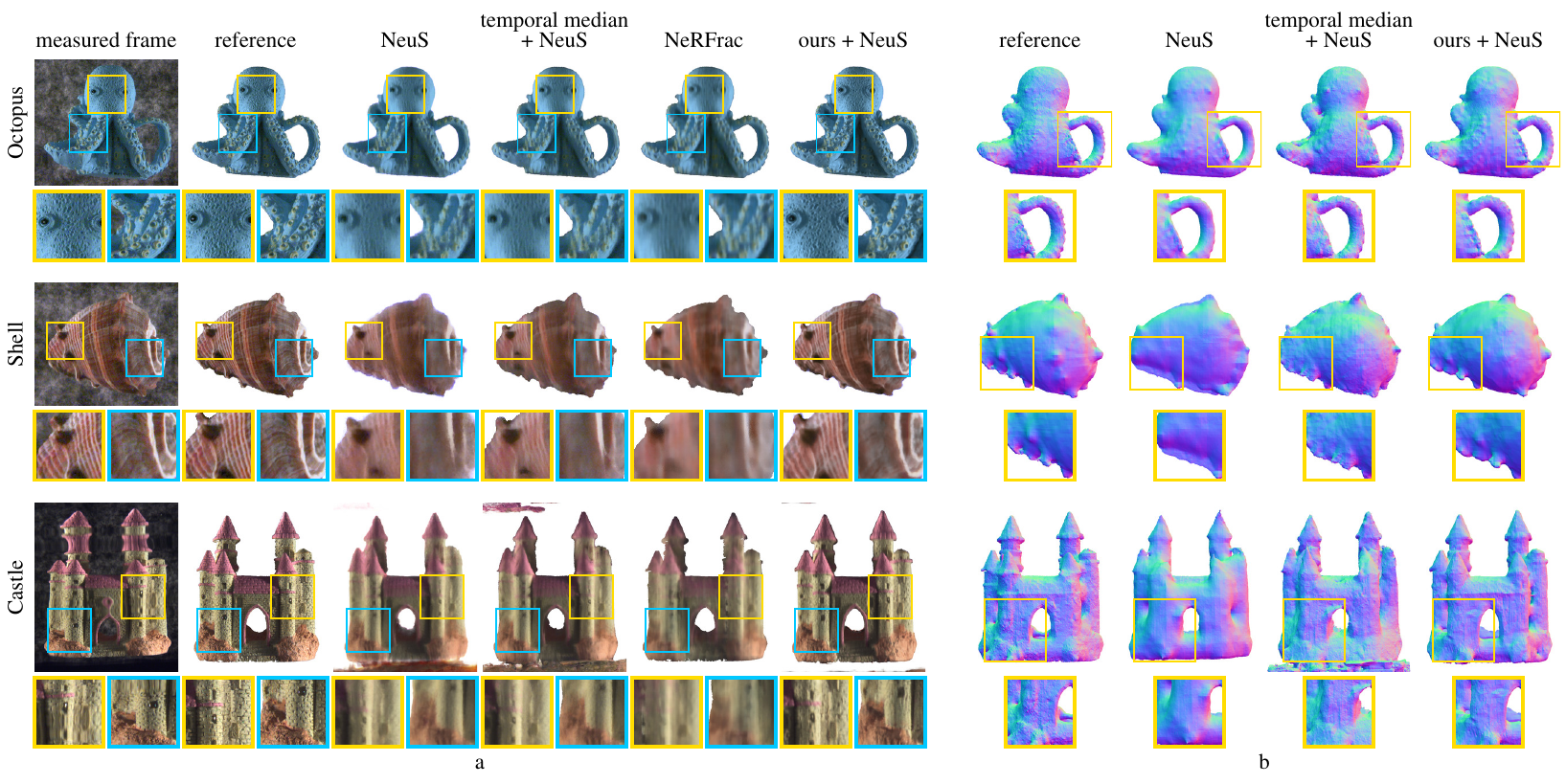}
  \caption{\textbf{Real data, shape through water: octopus, shell, and castle.} (a) A measured frame, the still-water reference, and each method's rendering, with two zoomed insets. (b) Reconstructed normal maps, with still-water NeuS as reference.}
  \label{fig:supp_additional_results_shape_through_water}
\end{figure*}

\begin{figure*}[p]
  \centering
  \includegraphics[width=\textwidth]{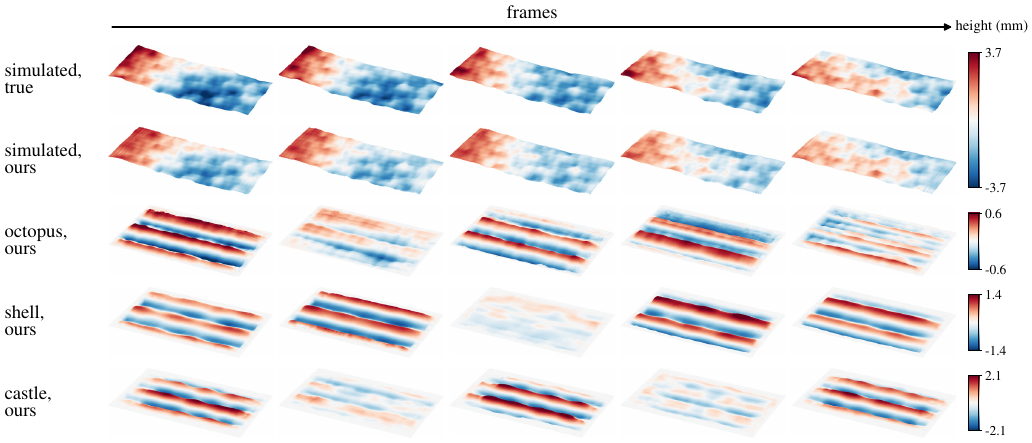}
  \caption{\textbf{Shape through water: recovered water surfaces.} The equivalent surface height recovered by ours over five consecutive frames, on the simulated tank beside the true surface and on the three real captures.}
  \label{fig:supp_water_surfaces}

  \vspace{2em}

  \includegraphics[width=\textwidth]{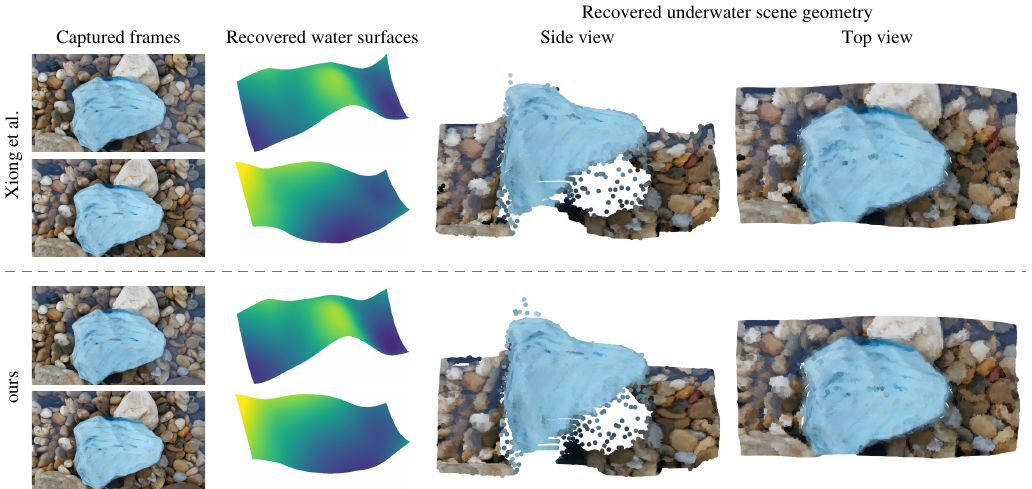}
  \caption{\textbf{Real data, shape through water without a background pattern.} The example of Xiong~\etal~\cite{xiong2021inthewild}, by their code (top) and by our generator and tracer in their pipeline (bottom): two captured frames, the water surface recovered at each, colored by height, and the recovered scene from the side and from above.}
  \label{fig:supp_additional_results_xiong}
\end{figure*}

\cref{fig:supp_additional_results_shape_through_water} shows the three objects of \cref{tab:sdf_real}, and \cref{tab:supp_sdf_geometry} gives the accuracy and the completeness of their surfaces against the still-water reference. Ours has the lowest accuracy error on all three objects and the lowest completeness error on the castle and the shell; on the octopus, NeuS with the waves ignored is more complete. On the simulated tank, where the shape and the water surface are known, ours is the most accurate in every metric (\cref{tab:supp_sdf_sim,fig:supp_sdf_sim}). \cref{fig:supp_water_surfaces} shows the water surfaces that ours recovers; on the simulated tank, they follow the true surface.

Our method also works without a background pattern. \cref{fig:supp_additional_results_xiong} shows the example of Xiong~\etal~\cite{xiong2021inthewild}, a rock under moving water seen by a single camera. With our generator and tracer in their pipeline, we reproduce the scene and the water surfaces that their method recovers.

\subsection{Dynamic GRIN optimization}
\begin{figure*}[p]
  \centering
  \includegraphics[width=0.7\textwidth]{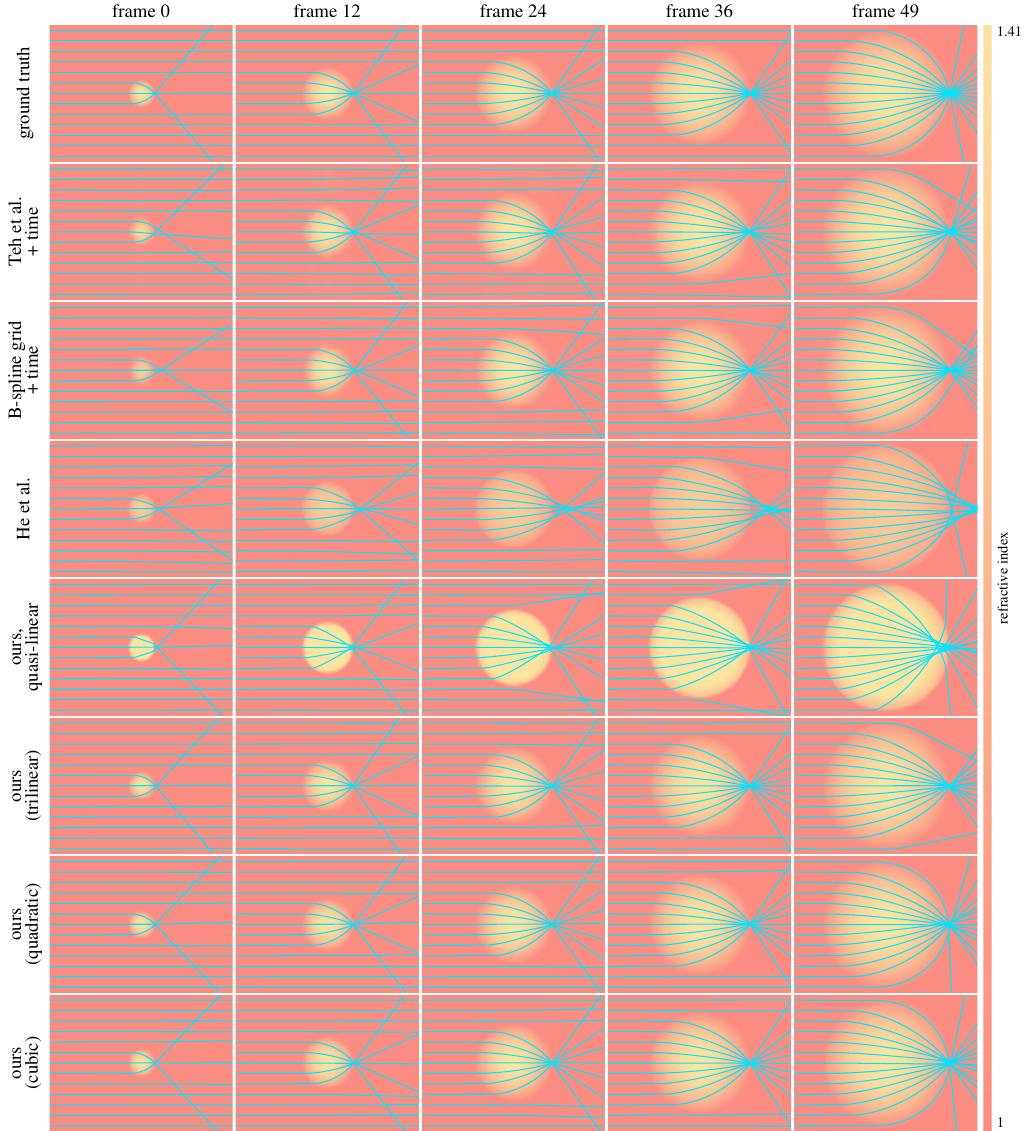}
  \caption{\textbf{Growing Luneburg lens.} Parallel rays traced through the true lens and through each reconstruction at five frames, over the refractive index on the mid-plane. A Luneburg lens focuses them on its rim.}
  \label{fig:supp_additional_results_luneburg}

  \vspace{1em}

  \captionsetup{type=table}
  \caption{\textbf{Growing Luneburg lens: all methods.} Relative $\ell_2$ error and PSNR of the reconstructed index over the 50 frames, and training time (min:s). The focus error is the rms distance by which parallel rays traced through the reconstruction pass the true focus on the rim, in percent of the lens radius. With the quasi-linear forward model the recovered index is too high throughout the lens (rel.\ $\ell_2$ 0.949), but its rays still meet near the rim, so its focus error is close to that of Teh~\etal\ + time: the index error and the focus error measure different things.}
  \label{tab:supp_lens}
  \small
  \begin{tabular*}{\textwidth}{@{\extracolsep{\fill}}lcccc@{}}
    \toprule
    method & rel.\ $\ell_2$ & PSNR (dB) & focus error (\%) & time \\
    \midrule
    Teh~\etal~\cite{teh2022adjoint} + time & 0.103 & 42.0 & 4.35 & \textbf{4:22} \\
    B-spline grid + time & 0.149 & 38.3 & 4.10 & 31:10 \\
    \midrule
    He~\etal~\cite{he2026tensor} & 0.223 & 34.2 & 13.83 & 39:07 \\
    Lu~\etal~\cite{lu2026neural} & 0.202 & 35.8 & 11.97 & 144:00 \\
    \midrule
    ours, quasi-linear forward model & 0.949 & 21.6 & 4.07 & 19:08 \\
    ours (trilinear) & 0.032 & 52.2 & 1.74 & 5:26 \\
    ours (quadratic) & 0.022 & 55.2 & 1.20 & 6:10 \\
    ours (cubic) & \textbf{0.019} & \textbf{56.2} & \textbf{1.08} & 6:11 \\
    \bottomrule
  \end{tabular*}
\end{figure*}

\cref{fig:supp_additional_results_luneburg} traces parallel rays through each reconstruction of the growing Luneburg lens, and \cref{tab:supp_lens} lists the errors of all methods. Beside the error of the index, it reports a focus error: how far the traced rays pass from the true focus on the rim. Ours with cubic interpolation has the lowest focus error, 1.08\% of the lens radius, against 1.20\% and 1.74\% with quadratic and trilinear interpolation and 4.35\% for the grid of Teh~\etal~\cite{teh2022adjoint} + time. The supplemental videos show these rays over all frames, and the two clips formed by the caustic display of \cref{fig:display}.

\end{document}